\documentclass[10pt,twocolumn,letterpaper]{article}

\usepackage[pagenumbers]{cvpr} % To force page numbers, e.g. for an arXiv version

\iftoggle{cvprfinal}{\iftoggle{cvprpagenumbers}{\def\arxivversion{}}{}}{}

\usepackage[T1]{fontenc}
\usepackage{graphicx}
\usepackage{amsmath}
\usepackage{amssymb}
\usepackage{booktabs}
\usepackage{multirow}
\usepackage{xcolor}
\usepackage{colortbl}
\definecolor{grprow}{HTML}{E4ECF2}
\definecolor{deltagreen}{HTML}{2E7D32}
\newcommand{\dgain}[1]{\textcolor{deltagreen}{\textbf{#1}}}
\usepackage{xspace}
\usepackage{microtype}
\usepackage[font=small,labelfont=bf]{caption}
\usepackage{subcaption}

\newcommand{\ours}{VideoTBA\xspace}
\newcommand{\oursft}{VideoTBA-SFT\xspace}

\newcommand{\best}[1]{\textbf{#1}}
\newcommand{\second}[1]{\underline{#1}}

\usepackage{etoolbox}
\AtBeginEnvironment{tabular}{\renewcommand{\arraystretch}{0.95}}
\AtBeginEnvironment{tabular*}{\renewcommand{\arraystretch}{0.95}}

\definecolor{cvprblue}{rgb}{0.21,0.49,0.74}
\usepackage[pagebackref,breaklinks,colorlinks,allcolors=cvprblue]{hyperref}
\usepackage[capitalize]{cleveref}
\crefname{section}{Sec.}{Secs.}
\Crefname{section}{Section}{Sections}
\crefname{appendix}{Sec.}{Secs.}
\Crefname{appendix}{Section}{Sections}
\crefname{table}{Tab.}{Tabs.}
\Crefname{table}{Table}{Tables}
\crefname{figure}{Fig.}{Figs.}
\Crefname{figure}{Figure}{Figures}
\crefname{equation}{Eq.}{Eqs.}

\def\confName{CVPR}
\def\confYear{2027}

\title{VideoTBA: Building Time Budget Awareness into Long-Video Reasoning Agents}

\iftoggle{cvprfinal}{%
\author{Kangsan Kim$^{1,2}$\thanks{Work done during an internship at Amazon.} \quad Bhagyashree Puranik$^{1}$ \quad Rohit Gupta$^{1}$ \quad Jayakrishnan Unnikrishnan$^{1}$
\\[10pt]
$^{1}$Amazon \qquad $^{2}$KAIST\\[3pt]
{\fontsize{11}{13}\selectfont\textit{kangsan.kim@kaist.ac.kr}}
\ifdefined\arxivversion
\\[2pt]
{\fontsize{11}{13}\selectfont\url{https://videotba.github.io/}}
\fi}
}{%
\author{Anonymous CVPR submission}
}

\makeatletter
\renewcommand\paragraph{\@startsection{paragraph}{4}{\z@}{1.5ex \@plus .5ex \@minus .2ex}{-1em}{\normalfont\normalsize\bfseries}}
\makeatother

\begin{document}
\maketitle
\begin{abstract}
Current long video agents ignore how long the user is willing to wait. 
Given a short time budget, they frequently fail to answer within the budget, and when forced to answer, they are much less accurate. 
To address this, we introduce time-budgeted long video question answering, a new problem in which a video agent must answer within a user-specified wall-clock budget, and study how to train agents to adapt their strategy to the given budget. 
We first build a time-budgeted harness that reports the remaining time at every turn and enforces a strict deadline, and train VideoTBA, an 8B multimodal LLM agent, in two stages. 
Supervised fine tuning distills a teacher, whose trajectories are timed by a simulated student clock, which predicts how long each turn would take the student, so that it learns its own pace. 
Next, we introduce Time-Budgeted GRPO which rewards answers given in time and grounded in the retrieved evidence. 
Evaluated under diverse time budgets from 15 to 120 seconds on four long-video reasoning benchmarks, VideoTBA sets a new Pareto front of accuracy over time budgets. VideoTBA is the most accurate method at every time budget on all four benchmarks, by up to 12.1 points, while answering in time on at least 97\% of the questions. 
Ablation studies show that the simulated clock adds up to 5.8 points over pacing by the teacher's clock and that the grounding judge keeps GRPO from running out the clock. 
Moreover, with a long budget, our time-budgeted SFT model beats the same student trained without a budget on three of four benchmarks, by up to 3.6 points. 
Together, these results show that teaching a video agent to plan around its time budget lets it answer in time without giving up accuracy.
\end{abstract}

\section{Introduction}
\label{sec:intro}

\begin{figure}[t]
  \vspace{-0.1in}
  \centering
  \includegraphics[width=\linewidth]{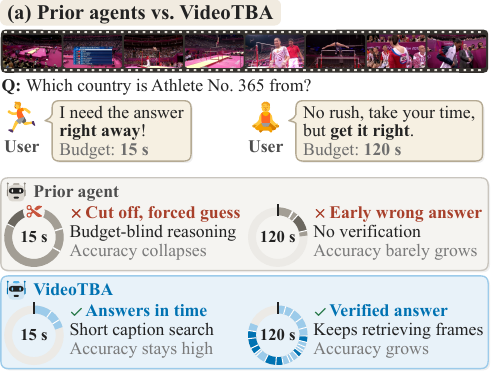}\\[4pt]
  \includegraphics[width=\linewidth]{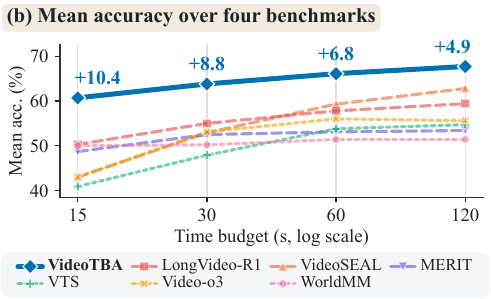}
  \caption{\textbf{Time-budgeted long video QA.} \textbf{(a)} Rings are budgets and arcs are turns from real LVBench runs (dark: frame retrieval, light: caption retrieval). \textbf{(b)} Mean accuracy over four benchmarks and the margin of \ours over the best baseline.}
  \label{fig:teaser}
\end{figure}

Video agents have advanced long video understanding by reasoning step by step and calling tools, such as searches over a structured memory of the video or frame retrieval, to gather only the evidence that each question needs~\cite{ref12,ref13,ref3,ref4,kim2026maegoqa}. This design has brought large accuracy gains on benchmarks such as LVBench~\cite{ref1} and Video-MME~\cite{ref2}. Accuracy, however, is not all that matters in deployment. A user scrubbing through a recording for a quick answer may wait a few seconds, while an analyst searching hours of footage for a specific event may wait minutes for a careful one, and video search or editing services must often return a result within a fixed response-time limit. Some recent agents reduce the number of reasoning steps or tool calls~\cite{ref3,ref51,kim2025videoicl}, but always cutting cost does not fit a user who will wait longer for a more accurate answer. Moreover, none is told how much time it has, and \emph{wall-clock time enters neither their harness nor their training objective}.

To quantify this, we evaluate recent agents under explicit budgets from 15 to 120 seconds, telling each agent its budget at the start and forcing an answer when time runs out. We find two weaknesses in existing methods. \textbf{First, they often fail to answer within the budget.} They follow the procedure they were designed or trained for regardless of the time they are given, and run out of time. With a 15-second budget, VideoSEAL~\cite{ref4} answers in time on only 6--18\% of the questions and LongVideo-R1~\cite{ref3} on 21--42\%, depending on the benchmark. \textbf{Second, when forced to answer at the deadline, their overall accuracy is low.} On the same LVBench questions, VideoSEAL is correct on 37\% when forced at 15 seconds but on 58\% with 120 seconds, and agents that do finish in time, such as WorldMM~\cite{ref32}, stop after a few steps. As a result, on the mean over the four benchmarks, no prior agent exceeds 63\% at any budget, and five of the six stay below 60\% even at 120 seconds (\cref{tab:main}).

We aim to build a long video agent that reads its time budget and spends it well: accurate at a tight deadline, better when more time is available, and almost never late. We call this agent \textbf{\ours} (\underline{Video} agent with \underline{T}ime \underline{B}udget \underline{A}wareness). It runs in a harness that gives it the budget as an input, reports the remaining time after every turn, and forces an answer at the deadline (\cref{sec:harness}). We first train a student, Qwen3-VL-8B~\cite{ref5}, with supervised fine-tuning (SFT) on trajectories of a strong teacher, Kimi K3~\cite{ref7}, which raises a problem absent from ordinary distillation. The time taken for a turn is set by the model's own token generation and its growing multimodal context, so the API-served teacher runs at a different speed than the small student, and a trajectory that fits the budget on the teacher's clock teaches the student a pace it cannot keep. We address this by employing \textbf{a simulated student clock}, a latency model of the student's serving stack that predicts the time of each turn from its token and image counts within 0.6\%. During data generation, the elapsed time is estimated using the student clock after every teacher turn, so each trajectory shows the remaining time the student will see at test time. 

We then refine the agent with \textbf{Time-Budgeted GRPO}, a novel reinforcement learning method built on GRPO~\cite{ref6} whose reward depends on the trajectory's adherence to the time budget as well as the grounding of the responses in evidence, in addition to accuracy. The reward differs across four cases, depending on whether the answer is correct and whether it is given in time or forced at the deadline. In addition, a correct final answer can be a lucky guess rather than the result of the evidence the agent gathered, which makes an outcome-only reward noisy. A grounding judge therefore reads each correct rollout and sets its reward to zero when the retrieved evidence and reasoning do not support the answer, so that the agent is rewarded for answers it derives from the video rather than for lucky guesses. Plain GRPO with an outcome-only reward, by contrast, learns to keep searching until the deadline. It runs out of time on up to 95\% of the questions at 120 seconds, and its accuracy drops at long budgets (\cref{fig:ablation}).

We compare with six recent long video agents on LVBench~\cite{ref1}, Video-MME (long)~\cite{ref2}, LongVideoBench (long)~\cite{ref8} and MLVU~\cite{ref62} under the same budget-constrained protocol. \ours outperforms every baseline at every budget, by 2.6 to 10.4 points on the four-benchmark mean (\cref{fig:teaser}b and \cref{tab:main}), while answering in time on at least 97\% of the questions. Rather than simply taking longer, it changes how it works (\cref{tab:ours_stats}), relying on light caption searches under a short budget and reasoning three times longer per turn with about four times more frame retrievals under a long one.
Our ablations show that SFT data generated with the simulated student clock adds up to 5.8 points over pacing by the teacher's clock and that Time-Budgeted GRPO avoids the collapse of plain GRPO. The policy, trained only with Qwen3-VL-8B captions on A100 GPUs, also transfers to other caption models and GPUs without retraining, which suggests that it reads the remaining time rather than memorizing training latencies.

Our contributions are as follows:
\begin{itemize}
\item We introduce the problem of \textbf{time-budgeted long video question answering} and show that current agents fail to adhere to time budgets, and underperform when forced to answer at the deadline.
\item We present \textbf{\ours}, a long video agent that adapts its strategy to the time budget and sets a new Pareto front of accuracy over budgets on all four benchmarks.
\item We propose \textbf{a simulated student clock}, a novel method to generate SFT data timed at the student's latency rather than the teacher's, improving SFT by up to 5.8 points.
\item We propose \textbf{Time-Budgeted GRPO}, a novel reinforcement learning method that rewards correct, grounded answers given in time and avoids plain GRPO's collapse.
\end{itemize}

\section{Related Work}
\label{sec:related}

\begin{figure*}[t]
  \centering
  \includegraphics[width=0.95\textwidth]{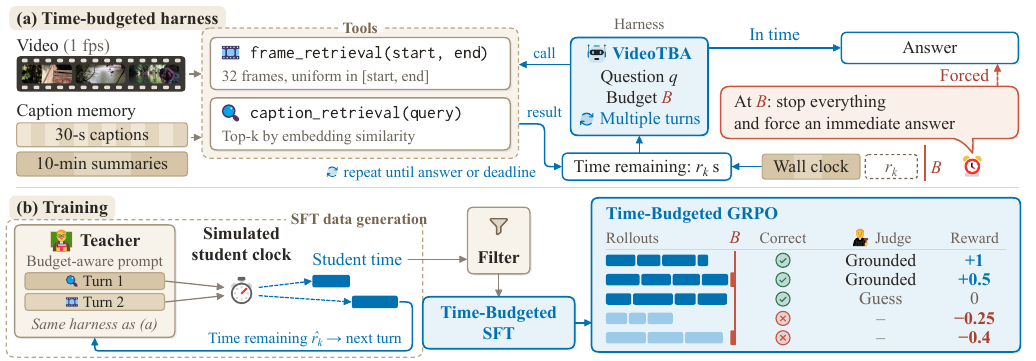}
  \caption{\textbf{Overview of \ours.} \textbf{(a)} Every turn, the agent searches captions or retrieves frames and sees the remaining time; at the deadline $B$, everything stops and the agent must answer immediately. \textbf{(b)} Teacher trajectories are timed by the simulated student clock and filtered for SFT; GRPO then rewards rollouts that are correct, in time and grounded.}
  \label{fig:overview}
\end{figure*}

\paragraph{Long video agents.}
Early agents reason with a language model over textual or structured surrogates of the video, selecting frames iteratively~\cite{ref25}, querying temporal and object memories~\cite{ref26}, compressing frame tokens into a long-term memory~\cite{ref27}, aggregating clip captions~\cite{ref28,ref29}, or casting the task as document or multimodal retrieval~\cite{ref30,ref31,gupta2026ville,jeong2025videorag,yeo2026universalrag}. Recent systems retrieve adaptively from hierarchical memories~\cite{ref13,ref33}: WorldMM~\cite{ref32} combines episodic, semantic and visual memories, and MERIT~\cite{ref54} queries a simple multi-key episodic memory. Another line trains the video model with RL~\cite{ref34,ref35,ref36,ref37}, and agentic methods learn multi-turn policies that search a video database~\cite{ref12}, interleave reasoning with temporal grounding~\cite{ref38,ref39,ref40}, or zoom into frames and segments~\cite{ref41,ref42,ref43,ref44,ref14}. LongVideo-R1~\cite{ref3} navigates a caption hierarchy with few reasoning steps, VTS~\cite{ref55} searches a temporal tree with backtracking, Video-o3~\cite{ref56} interleaves clue seeking with multi-hop reasoning, and VideoSEAL~\cite{ref4} decouples evidence planning from answer authority. Some reduce tool calls, but all optimize accuracy alone: inference time enters neither their training nor their evaluation, and they behave poorly under explicit time budgets (\cref{sec:main,sec:usage}).

\paragraph{Budget-aware reasoning and agents.}
Prior work mostly measures budgets in tokens or tool calls. Token budgets address the overthinking of reasoning models~\cite{ref45}, either at decoding time~\cite{ref46} or by training with RL to follow a target length~\cite{ref47} or to answer well when cut at a sampled budget~\cite{ref57}. Tool-call budgets limit how often an agent acts, through planning under a fixed budget~\cite{ref48}, avoiding unnecessary calls~\cite{ref49}, or reporting the remaining calls at each step~\cite{ref50}. CASE~\cite{ref51} learns when a long video agent should stop to save tokens, and AdaLLaVA~\cite{ref58} adapts a multimodal model's computation to a latency budget. Few agents consider wall-clock time. Timely Machine~\cite{ref52} trains text agents under simulated tool delays, and On the Clock~\cite{ref53}, closest to our setting, shows text agents their remaining time and finds that agents trained to meet a deadline still fail to use additional time. Both study text tasks in which most of the time is spent in the environment, and real-time reasoning agents~\cite{ref59} approximate their own thinking time by output tokens. In long video QA, the time is instead set by the model's own generation over a growing multimodal context, so it depends on the model that produced the trajectory.

\section{Method}
\label{sec:method}

We formalize time-budgeted long video question answering (\cref{sec:problem}) and describe its harness (\cref{sec:harness}). We then introduce the simulated student clock (\cref{sec:clock}) and use it to train the agent with Time-Budgeted SFT (\cref{sec:sft}) and Time-Budgeted GRPO (\cref{sec:grpo}). \Cref{fig:overview} gives an overview.

\subsection{Problem Formulation}
\label{sec:problem}

Given a long video $V$, a question $q$ with answer $y$, and a time budget of $B$ seconds, the agent must answer within $B$ seconds of wall-clock time. At each turn $k$, the policy $\pi_\theta$ reads the history $h_k$ and the remaining time $r_{k-1}$ reported after the previous turn, with $r_0 = B$, takes an action $a_k \sim \pi_\theta(\cdot \mid h_k, r_{k-1})$ such as a tool call or an answer, and receives an observation $o_k$ such as retrieved captions or frames. Each turn takes wall-clock time $\ell_k$, covering prefill, token generation and tool execution, so that after turn $k$ the remaining time is $r_k = B - t_k$, where $t_k = \sum_{k' \le k} \ell_{k'}$ is the elapsed time. The episode ends when the agent answers or when \mbox{$r_k \le 0$}, in which case the environment forces an answer $\hat{y}$ from the current history. We seek a single policy that is accurate under any budget,
\begin{equation}
  \max_\theta \; \mathbb{E}_{(V,q,y) \sim \mathcal{D},\, B \sim p(B)} \big[ \mathbf{1}[\hat{y} = y] \big].
  \label{eq:objective}
\end{equation}

\subsection{Time-Budgeted Agent Harness}
\label{sec:harness}

\paragraph{Hierarchical caption memory.}
Before any question is asked, we split each video into 30-second windows, sample frames at 1 fps, and caption each window with a vision-language model, asking for absolute timestamps, verbatim on-screen text, and explicit entities and counts. Every 20 consecutive 30-second captions are summarized into a 10-minute caption that carries these details to the coarser level. The memory $\mathcal{M}$ pools both levels with their time spans, so one search can return a precise 30-second description or a broad 10-minute summary.

\paragraph{Retrieval tools.}
\texttt{caption\_retrieval(query)} searches $\mathcal{M}$ with a free-form query $\tilde{q}$ written by the agent. Each caption is split offline into overlapping chunks $u$ that are embedded once by a text encoder $E$, and at query time the chunks are scored by $s(\tilde{q}, u) = \cos\big(E(\tilde{q}), E(u)\big)$. It returns the top-$k$ chunks, at most one per caption, with the time spans of their captions, and is mainly used to locate relevant moments. Given start and end times $t_s$ and $t_e$ in seconds chosen by the agent, \texttt{frame\_retrieval(start, end)} returns $\min(32,\, t_e - t_s + 1)$ frames sampled uniformly from $[t_s, t_e]$, each tagged with its timestamp. A wide interval gives a sparse overview of a long stretch, and a narrow one a dense view of a short event at up to 1 fps. Frames are decoded on demand and processed by every later turn, so the agent trades detail against time.

\paragraph{Time awareness and deadline enforcement.}
The system prompt states that every message ends with the remaining time, and we append \emph{``Time remaining: $\lfloor r_k \rfloor$ seconds.''} to the first user message and to every tool result. A turn or tool call may start whenever $r_k > 0$. At the deadline, generation is truncated, running tools are abandoned and late results are discarded. We then append a fixed instruction $p_{\mathrm{force}}$ stating that time is up, prefill the answer action, and sample $\hat{y} \sim \pi_\theta(\cdot \mid h_k, p_{\mathrm{force}})$ with decoding restricted to the valid options. The median delay of a forced answer is at most 0.23 seconds per method and benchmark, and at most 0.2\% of the answers of any method arrive more than one second after the deadline (Suppl.~C). Baselines receive the same budget statement, remaining-time messages and deadline enforcement, adapted to each method.

\subsection{Simulated Student Clock}
\label{sec:clock}

We train the student on trajectories of a much larger teacher served through an API. The teacher's latency differs from the student's both in scale and from turn to turn, so the remaining times seen in training would not match those seen at test time (\cref{sec:clock_analysis}). We therefore replace measured time with a latency model of the student. The time taken for a turn splits into the latency $\ell_{\mathrm{m}}$ of the LLM call and the latency $\ell_{\mathrm{t}}$ of its tool call, $\ell_k = \ell_{\mathrm{m}} + \ell_{\mathrm{t}}$. For a turn whose prompt has $P$ tokens, of which $N$ are not covered by the prefix cache, that generates $D$ tokens and adds $F_{\mathrm{new}}$ new images, we predict
\begin{equation}
  \hat{\ell}_{\mathrm{m}} = \underbrace{\alpha + \lambda P}_{\text{overhead}} \mkern-1.5mu+\mkern-1.5mu \underbrace{\beta N + \gamma N \bar{P}}_{\text{prefill}} \mkern-1.5mu+\mkern-1.5mu \underbrace{\phi F_{\mathrm{new}}}_{\text{vision}} \mkern-1.5mu+\mkern-1.5mu \underbrace{D(\kappa + \eta P)}_{\text{generation}} .
  \label{eq:latency}
\end{equation}
Each term is the latency of one stage of transformer inference (illustrated in Fig.~S1). $\alpha$ is a fixed per-turn latency of request handling, $\lambda P$ the work outside the GPU kernels that grows with the conversation, such as tokenizing it, $\beta N$ the linear compute of the new prompt tokens, $\gamma N\bar{P}$ their attention to the context, with $\bar{P} = P - N/2$ its mean length over the new tokens, $\phi F_{\mathrm{new}}$ the vision encoder, $\kappa D$ the weight reads of token generation and $\eta DP$ the KV-cache reads of every generated token. We fit the seven coefficients of $\hat{\ell}_{\mathrm{m}}$ with a Huber loss on 69,283 LLM calls of the student served with vLLM~\cite{ref9} on an A100-80GB GPU, recorded on 6,563 training questions from 684 videos. No evaluation question is used. In 5-fold cross-validation split by video, its per-turn error is 0.61\% (95th percentile 1.7\%). The tool latency $\hat{\ell}_{\mathrm{t}}$ is fitted on measured tool calls of the student. A caption search takes a constant $c_{\mathrm{cap}}$. Frame retrieval decodes frames, so its time $c_{\mathrm{frame}}(n, \Delta) = \mu_0 + \mu_1 n + \mu_2\, n \ln(1 + \Delta/n)$ grows with the number of frames $n$ and their spacing over $\Delta$ seconds. The clock is deterministic. A simulated turn takes $\hat{\ell}_k = \hat{\ell}_{\mathrm{m}} + \hat{\ell}_{\mathrm{t}}$, and $\hat{r}_k = B - c_{\mathrm{open}} - \sum_{k' \le k} \hat{\ell}_{k'}$ replaces $r_k$, with $c_{\mathrm{open}}$ the constant time to open the video.

\subsection{Time-Budgeted Supervised Fine-Tuning}
\label{sec:sft}

\paragraph{Prompting the teacher to adapt to its budget.}
For each training question we sample a budget $B$ uniformly at random from the whole seconds in $[15, 150)$ and run the teacher, Kimi K3~\cite{ref7}, in our harness with the same tools and memory as the student. Since this general-purpose teacher is not tuned for time budgets, we augment its system prompt with a budget strategy that is withheld from the student. When little time remains, the teacher writes short reasoning and commits to an answer. When time is ample, it reasons at length, keeps retrieving while its evidence is incomplete, and tries to verify its candidate before committing. The prompt also states the expected latency of a reasoning turn and of each tool on the student, from which the teacher can estimate how many turns the remaining time allows (strategy in Tab.~S11).

\paragraph{Timing every teacher turn at the student's speed.}
We do not update the remaining time for each turn with the teacher's elapsed time. Instead, after each teacher turn $k$, we compute the latency $\hat{\ell}_k$ that the student would incur for the same turn with the latency model, applied to the student's tokenization of the prompt and of the visible reply, plus the student's tool latency. The remaining budget is updated as $\hat{r}_k = \hat{r}_{k-1} - \hat{\ell}_k$ with $\hat{r}_0 = B - c_{\mathrm{open}}$, the next observation reports $\hat{r}_k$, and the deadline is enforced when $\hat{r}_k \le 0$. For instance, a turn that takes the teacher 8\,s on the API but would take the student 2.5\,s reduces the budget by 2.5\,s. The collected trajectories are thus paced at the student's speed, regardless of API load.

\paragraph{Supervised fine-tuning.}
When we build the training data, we replace the system prompt with the standard student prompt, so the student sees exactly its test-time inputs and must learn the strategy from the teacher's behavior alone. We keep a trajectory $\tau = (h_1, a_1, o_1, \dots, a_T)$ only if it answers correctly before the deadline, parses cleanly, contains no repeated or malformed actions, never refers to the strategy, and is ruled grounded by a majority of three votes of the grounding judge (\cref{sec:grpo}). We train with the next-token loss on the teacher's turns only,
\begin{equation}
  \mathcal{L}_{\mathrm{SFT}}(\theta) = - \mathbb{E}_{(V,q,B,\tau) \sim \mathcal{D}_{\mathrm{SFT}}} \textstyle\sum_{k=1}^{T} \log \pi_\theta\big(a_k \mid h_k, \hat{r}_{k-1}\big).
  \label{eq:sft}
\end{equation}

\subsection{Time-Budgeted GRPO}
\label{sec:grpo}

SFT teaches the student to plan as the teacher does, but the two models differ in capability, so a strategy that works for the teacher may fail for the student. We therefore propose Time-Budgeted GRPO, which refines the policy on its own rollouts under the simulated student clock. It builds on GRPO~\cite{ref6} and adds two components for our setting, a grounding judge and a reward that depends on the trajectory's adherence to the time budget as well as the grounding of the responses in evidence, in addition to accuracy.

\paragraph{Grounding judge.}
A correct answer may be a lucky guess, and rewarding it teaches the policy to commit before looking. A grounding judge, an LLM, therefore reads the whole trajectory: the question with the correct option marked, every turn's reasoning and remaining time, every tool result, and every retrieved frame as the exact image the policy received. It rules an answer grounded, $g(\tau) = 1$, if every claim about the video that the answer rests on is supported by the tool results, and $g(\tau) = 0$ otherwise, including for an unsupported guess. Only correct rollouts are judged, with one vote each.

\paragraph{Reward.}
The reward $R(\tau)$ of a rollout $\tau$ is a base reward $R_0(\tau)$, set by correctness, the deadline and the judge verdict $g(\tau)$, minus a penalty for malformed turns,
\begin{equation}
\begin{aligned}
  R(\tau) &= R_0(\tau) - \min\big(\xi_{\max},\; \xi\, e(\tau)\big), \\
  R_0(\tau) &= \begin{cases}
    g(\tau) & \text{correct, before the deadline,} \\
    \omega\, g(\tau) & \text{correct, forced answer,} \\
    -\delta_{\mathrm{w}} & \text{wrong, before the deadline,} \\
    -\delta_{\mathrm{f}} & \text{wrong and forced, or } k > K_{\max},
  \end{cases}
\end{aligned}
  \label{eq:reward}
\end{equation}
where $e(\tau)$ counts unparsed turns and repeated tool calls, and $K_{\max}$ caps the number of turns of a rollout. We choose $\omega < 1$ and $\delta_{\mathrm{f}} > \delta_{\mathrm{w}} > 0$, which makes overshooting the deadline costly and a wrong forced answer worse than a wrong committed one, so running out the clock never beats answering. An ungrounded correct answer gets zero, not a penalty, which discourages guessing but not answering.

\paragraph{Objective.}
For each question we draw a budget uniformly from $[15, 60]$, $[60, 120]$ or $[120, 150]$ seconds, with probabilities 0.25, 0.45 and 0.30 respectively. We weight longer budgets more because they are where agents fail to use the extra time and where plain GRPO collapses. We sample $G = 8$ rollouts from $\pi_{\theta_{\mathrm{old}}}$, six at temperature 1 for exploration and two with the sampling settings of our evaluation (temperature 0.7, top-$p$ 0.8, top-$k$ 20), so that each group also contains rollouts sampled as at test time. Following Dr.~GRPO~\cite{ref10}, we use the group-centered advantage $A_i = R(\tau_i) - \frac{1}{G}\sum_{i'} R(\tau_{i'})$ without standard-deviation normalization and optimize the token-level objective of DAPO~\cite{ref11},
\begin{equation}
\begin{split}
  \mathcal{J}(\theta) = \mathbb{E}\Big[ &\tfrac{1}{\sum_{i} |\tau_i|} \textstyle\sum_{i, j} \min\big( \rho_{i,j} A_i, \\
  &\mathrm{clip}(\rho_{i,j}, 1{-}\epsilon_{\mathrm{l}}, 1{+}\epsilon_{\mathrm{h}})\, A_i \big) \Big],
\end{split}
  \label{eq:grpo}
\end{equation}
where $\rho_{i,j} = \pi_\theta / \pi_{\theta_{\mathrm{old}}}$ is the probability ratio of the $j$-th token generated in rollout $i$. The sums and $|\tau_i|$ run only over tokens the policy generates, so tool results and harness messages are masked from the loss. We use asymmetric clipping with $\epsilon_{\mathrm{l}} = 0.2$ and $\epsilon_{\mathrm{h}} = 0.28$, discard most groups in which all or none of the rollouts are correct and grounded, with forced correct answers counted as correct (Suppl.~A), and use no KL penalty. Rollouts are timed by the simulated clock of \cref{sec:clock}, not by the wall clock of the training GPUs, so the policy learns the latency of the deployment GPU.

\section{Experiments}
\label{sec:exp}

\subsection{Setup}
\label{sec:setup}

\begin{table*}[t]
  \vspace{-0.1in}
  \centering
  \caption{\textbf{Accuracy (\%) under time budgets of 15 to 120 seconds}, averaged over three seeds, with forced answers counted as predictions. Our models are evaluated with two caption memories: Qwen3-VL-8B, the captioner used in training, and Claude Sonnet 5. Baselines use their own pipelines. Best in \textbf{bold}, second \underline{underlined}.}
  \label{tab:main}
  \scriptsize
  \setlength{\tabcolsep}{2.6pt}
  \begin{tabular*}{\textwidth}{@{\extracolsep{\fill}}l cccc c cccc c cccc c cccc@{}}
    \toprule
    & \multicolumn{4}{c}{\textbf{LVBench}} && \multicolumn{4}{c}{\textbf{Video-MME (long)}} && \multicolumn{4}{c}{\textbf{LongVideoBench (long)}} && \multicolumn{4}{c}{\textbf{MLVU (dev)}} \\
    \cmidrule{2-5} \cmidrule{7-10} \cmidrule{12-15} \cmidrule{17-20}
    Budget (s) & 15 & 30 & 60 & 120 && 15 & 30 & 60 & 120 && 15 & 30 & 60 & 120 && 15 & 30 & 60 & 120 \\
    \midrule
    \midrule
    LongVideo-R1 {\tiny (CVPR'26)}~\cite{ref3} & 46.2 & 52.2 & 57.5 & 58.2 && \second{53.1} & \best{56.5} & \second{57.1} & 57.7 && 40.2 & 44.6 & 49.2 & 52.2 && 61.8 & 66.5 & 67.4 & 69.3 \\
    VideoSEAL {\tiny (ICML'26)}~\cite{ref4} & 43.1 & 52.8 & 57.2 & 60.6 && 38.6 & 47.3 & 53.3 & 55.8 && 42.1 & 48.9 & 58.0 & 63.4 && 48.4 & 62.7 & 68.8 & 71.6 \\
    MERIT {\tiny (ECCV'26)}~\cite{ref54} & 43.9 & 48.3 & 49.3 & 50.4 && 45.1 & 51.6 & 50.4 & 49.9 && 46.7 & 48.3 & 50.4 & 51.1 && 59.0 & 61.9 & 62.3 & 62.1 \\
    VTS {\tiny (NeurIPS'26)}~\cite{ref55} & 30.0 & 35.5 & 44.0 & 48.9 && 45.5 & 49.7 & 53.2 & 51.0 && 37.0 & 46.5 & 53.4 & 54.0 && 51.0 & 60.0 & 64.5 & 64.9 \\
    Video-o3 {\tiny (ICML'26)}~\cite{ref56} & 28.9 & 39.3 & 48.2 & 47.9 && 41.0 & 53.1 & 53.7 & 54.4 && 40.2 & 49.2 & 50.8 & 49.5 && 61.7 & 70.9 & 71.3 & 70.7 \\
    WorldMM {\tiny (CVPR'26)}~\cite{ref32} & 44.4 & 44.9 & 46.2 & 46.7 && 46.4 & 47.0 & 48.3 & 48.8 && 52.2 & 51.7 & 52.3 & 51.5 && 56.8 & 57.1 & 58.7 & 58.4 \\
    \midrule
    \multicolumn{20}{>{\columncolor{grprow}}l}{\textit{Qwen3-VL-8B captions}} \\
    Zero-shot & 41.9 & 44.3 & 46.1 & 46.1 && 45.4 & 47.4 & 46.9 & 48.1 && 46.6 & 48.1 & 47.3 & 50.2 && 58.0 & 59.3 & 61.3 & 61.3 \\
    \oursft (ours) & 53.0 & 57.1 & 59.0 & 60.2 && 50.7 & 53.0 & 54.7 & 56.9 && 53.0 & 56.1 & 59.6 & 61.0 && 67.2 & 68.6 & 71.3 & 71.5 \\
    \ours (ours) & \second{56.0} & 59.4 & 62.1 & \second{63.8} && 51.9 & \second{54.1} & 56.3 & \second{58.0} && 55.7 & 57.3 & 60.5 & \second{64.0} && \second{70.4} & \second{72.6} & \second{74.7} & \second{76.1} \\
    \quad \textbf{$\boldsymbol{\Delta}$ vs.\ zero-shot} & \dgain{+14.1} & \dgain{+15.1} & \dgain{+16.1} & \dgain{+17.7} &  & \dgain{+6.5} & \dgain{+6.7} & \dgain{+9.4} & \dgain{+9.9} &  & \dgain{+9.0} & \dgain{+9.2} & \dgain{+13.2} & \dgain{+13.8} &  & \dgain{+12.4} & \dgain{+13.3} & \dgain{+13.4} & \dgain{+14.7} \\
    \midrule
    \multicolumn{20}{>{\columncolor{grprow}}l}{\textit{Claude Sonnet 5 captions}} \\
    Zero-shot & 45.7 & 47.5 & 49.8 & 49.9 && 45.5 & 47.7 & 48.8 & 48.3 && 48.2 & 50.5 & 49.6 & 50.5 && 61.6 & 64.0 & 65.0 & 65.3 \\
    \oursft (ours) & 55.9 & \second{59.5} & \second{63.5} & 62.4 && 52.3 & 53.7 & 56.1 & 57.7 && \second{55.8} & \second{58.5} & \second{61.2} & 61.3 && 70.0 & 72.0 & 74.0 & 74.7 \\
    \ours (ours) & \best{58.3} & \best{61.9} & \best{64.6} & \best{65.9} && \best{54.1} & \best{56.5} & \best{59.3} & \best{59.9} && \best{58.2} & \best{61.2} & \best{63.1} & \best{66.4} && \best{72.2} & \best{75.5} & \best{77.3} & \best{78.6} \\
    \quad \textbf{$\boldsymbol{\Delta}$ vs.\ zero-shot} & \dgain{+12.6} & \dgain{+14.4} & \dgain{+14.8} & \dgain{+16.0} &  & \dgain{+8.6} & \dgain{+8.8} & \dgain{+10.5} & \dgain{+11.6} &  & \dgain{+10.0} & \dgain{+10.6} & \dgain{+13.5} & \dgain{+16.0} &  & \dgain{+10.6} & \dgain{+11.5} & \dgain{+12.2} & \dgain{+13.3} \\
    \bottomrule
  \end{tabular*}
\end{table*}

\paragraph{Benchmarks.}
We evaluate on four long video QA benchmarks. LVBench~\cite{ref1} has 1,549 multiple-choice questions on 103 videos with an average length of about 68 minutes. For Video-MME~\cite{ref2}, we use the long split of 900 questions on 300 videos of 30 to 60 minutes, without subtitles. For LongVideoBench~\cite{ref8}, following~\cite{ref12,ref13,ref14}, we keep the longest group of the validation set (15 to 60 minutes), with 564 questions on 188 videos. For MLVU~\cite{ref62}, we use the 2,174 multiple-choice questions of the dev set and report the mean accuracy over its seven tasks (M-avg).

\paragraph{Protocol.}
Every method is evaluated at budgets $B \in \{15, 30, 60, 120\}$ seconds on NVIDIA A100-80GB GPUs, one question at a time. The clock starts when the question is posed, the remaining time is reported after every turn, and an answer is forced at the deadline (\cref{sec:harness}). Memories such as caption indexes are built offline, and every later model or tool call counts toward the budget. Our models sample with temperature 0.7, top-$p$ 0.8 and top-$k$ 20, and episodes are capped at 50 turns as a safety limit. We run every configuration with three seeds and report the mean accuracy, counting forced answers as predictions.

\paragraph{Baselines.}
We compare with six recent long video agents, most built on 8B-scale backbones, whose tools range from caption search to a 32B video-QA model and API-served LLMs, and with the zero-shot student. \textbf{Zero-shot} is the untrained Qwen3-VL-8B~\cite{ref5} in our harness with the same memory and tools, which isolates the effect of training. \textbf{LongVideo-R1}~\cite{ref3}, \textbf{VideoSEAL}~\cite{ref4}, \textbf{MERIT}~\cite{ref54}, \textbf{VTS}~\cite{ref55}, \textbf{Video-o3}~\cite{ref56} and \textbf{WorldMM}~\cite{ref32} run with the official checkpoints, configurations and pipelines. To compare them under the same time budget, we only add the budget statement, the remaining time and the forced-answer request to their prompts, and every call they make, including calls to API-served models, counts toward the budget. Their components and settings are given in Suppl.~D.

\paragraph{Our models.}
\textbf{\oursft} is trained on teacher trajectories timed by the simulated student clock (\cref{sec:sft}), and \textbf{\ours} refines it with Time-Budgeted GRPO (\cref{sec:grpo}). Because the memory is built offline, we evaluate both with two caption memories: Qwen3-VL-8B, the captioner used to build the training data, and Claude Sonnet 5~\cite{ref19}, a stronger captioner the policy never saw during training.

\paragraph{Implementation.}
Training videos are captioned with Qwen3-VL-8B, captions are embedded with Jina Embeddings v5~\cite{ref20} in 300-token chunks, and caption retrieval returns $k = 3$ chunks. SFT data is collected with Kimi K3 on long videos from InfiniBench~\cite{ref21} (movies), ScaleLong~\cite{ref22}, LV-Haystack~\cite{ref23}, CG-Bench~\cite{ref61} and LongVideoDB, giving 8,751 training trajectories after filtering, and we fine-tune all parameters of Qwen3-VL-8B with verl~\cite{ref24} for 408 steps. GRPO starts from the SFT model, uses 6,523 multiple-choice questions from the same sources and $K_{\max} = 30$, and sets $\omega = 0.5$, $\delta_{\mathrm{w}} = 0.25$, $\delta_{\mathrm{f}} = 0.4$, $\xi = 0.1$ and $\xi_{\max} = 0.3$. The grounding judge is Claude Opus 5.5. We evaluate the checkpoint after 210 steps. The optimization settings and the constants of the simulated clock are in Suppl.~A.

\subsection{Main Results}
\label{sec:main}

\begin{figure*}[t]
  \vspace{-0.1in}
  \centering
  \begin{minipage}[t]{0.655\textwidth}
    \centering
    \vspace{0pt}
    \includegraphics[width=\linewidth]{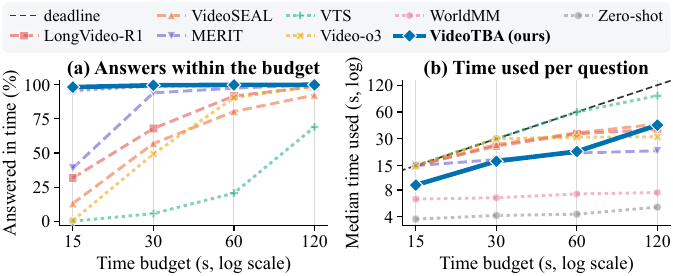}
    \caption{\textbf{How agents spend the budget} (four-benchmark mean; \ours: Qwen3-VL-8B captions). (a) Answered in time. (b) Median time used; dashed: deadline.}
    \label{fig:usage}
  \end{minipage}\hfill
  \begin{minipage}[t]{0.325\textwidth}
    \centering
    \vspace{0pt}
    \includegraphics[width=\linewidth]{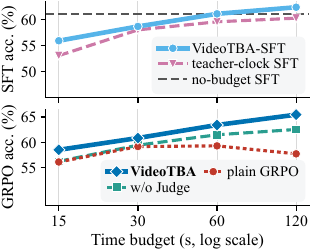}
    \caption{\textbf{Ablations} (four-benchmark mean, Qwen3-VL-8B). Top: SFT; bottom: GRPO.}
    \label{fig:ablation}
  \end{minipage}

  \vspace{6pt}
  \centering
  \includegraphics[width=0.95\linewidth]{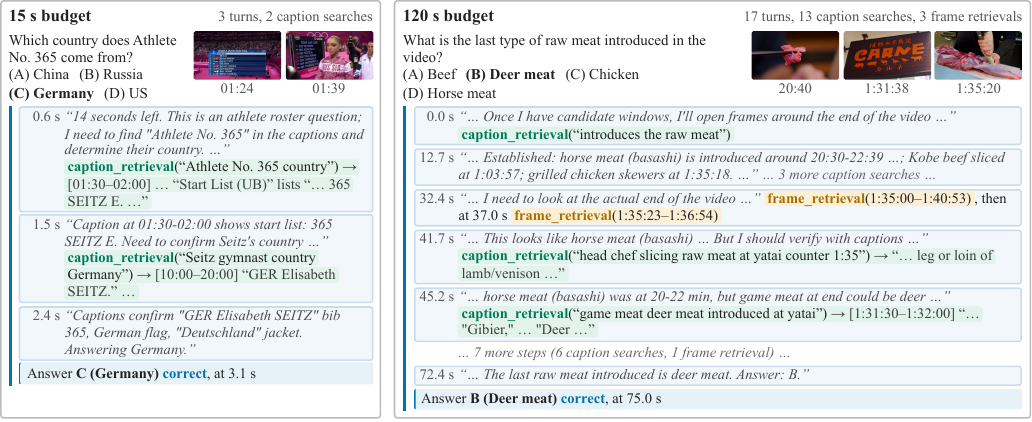}
\caption{\textbf{Two LVBench examples of \ours} with budgets of 15 seconds (left) and 120 seconds (right), Claude Sonnet 5 captions, seed 701. It answers after two caption searches at 15 seconds and checks frames against further caption searches at 120 seconds. Times are elapsed seconds at the start of each turn; thoughts are copied from the logs and shortened with ellipses.}
\label{fig:qualitative}
\end{figure*}

We report the accuracy of every method on the four benchmarks at each time budget in \cref{tab:main}.

\paragraph{Prior agents are not built for a deadline.}
The baselines are weak at short budgets and modest overall. On the mean over the four benchmarks (\cref{fig:teaser}b), VideoSEAL, VTS and Video-o3 lose 12.6 to 19.8 points from 120 to 15 seconds. None of them is designed or trained under a time budget, so they likely follow a fixed procedure regardless of the time left and overrun short deadlines (\cref{sec:usage}).

\paragraph{\ours sets a new Pareto front.}
With Sonnet captions, \ours is the most accurate method at every budget on all four benchmarks, tied with LongVideo-R1 only at 30 seconds on Video-MME. It keeps 60.7\% at 15 seconds, above what five of the six baselines reach at 120 seconds, and rises to 67.7\% at 120 seconds. On the four-benchmark mean, it leads the best baseline by 10.4 points at 15 seconds and 4.9 points at 120 seconds, and the margin reaches 12.1 points on LVBench.

\paragraph{The gains do not come from the captioner.}
To rule out caption quality, we also evaluate with the Qwen3-VL-8B captions used in training. \ours loses 1.8 to 3.9 points but stays the most accurate method in 13 of the 16 benchmark-budget pairs, trailing LongVideo-R1 only on Video-MME, although it relies only on 8B models while LongVideo-R1 queries a 32B video-QA model and VideoSEAL calls API-served LLMs.

\paragraph{Both training stages contribute.}
SFT improves over the zero-shot student by 5.3 to 14.1 points on every benchmark and budget, and GRPO adds another 0.9 to 5.1 points, most at 120 seconds, where it gains up to 5.1 points on LongVideoBench and 4.6 on MLVU. The zero-shot student barely benefits from a longer budget, gaining 3.3 to 4.2 points from 15 to 120 seconds on LVBench and MLVU, while \ours gains 5.7 to 7.8 points.

\section{Analysis}
\label{sec:analysis}

We analyze how the agents spend their budget (\cref{sec:usage}), the effect of the simulated clock (\cref{sec:clock_analysis}), ablations of the SFT budget, the GRPO design and the caption generator (\cref{sec:ablation}), and the robustness of \ours to hardware settings (\cref{sec:hw_robust}). All analyses use the protocol of \cref{sec:setup}.

\subsection{How Agents Spend the Budget}
\label{sec:usage}

\paragraph{Prior agents are cut off at short budgets.}
At 15 seconds (\cref{fig:usage}a, mean over the benchmarks), VideoSEAL answers within the budget on 13\% of the questions, LongVideo-R1 on 32\%, MERIT on 39\%, and VTS and Video-o3 on at most 1\%, because their first planning, generation or caption call alone exceeds the budget. On the same LVBench questions, VideoSEAL is correct on 37\% when forced at 15 seconds but on 58\% with 120 seconds, and LongVideo-R1 on 40\% against 55\%. \ours answers within the budget on at least 97\% of the questions on every benchmark and budget, and its rare forced answers are mostly at 15 seconds.

\paragraph{\ours adapts its strategy to the budget.}
We train \ours to read its budget and plan around it, and its behavior changes with the budget accordingly. As the budget grows, \ours spends clearly more time per question, while the baselines barely do (\cref{fig:usage}b and Tab.~S6). From 60 to 120 seconds, its median time grows by 21 seconds, against 3 seconds on average for the baselines other than VTS, which runs into the deadline. How it spends the time changes as well (\cref{tab:ours_stats}). Under a 15-second budget, it relies on light caption searches and short turns to gather evidence quickly. Under a 120-second budget, it takes twice as many turns, retrieves frames almost five times as often to verify its candidate, and writes three times longer reasoning per turn. This adaptation to the budget is likely why \ours outperforms the baselines at every budget.

\paragraph{Qualitative results.}
\Cref{fig:qualitative} shows \ours on one LVBench question at each end of the range. With 15 seconds, it answers correctly after two caption searches in 3.1 seconds, the first finding the athlete in a start list and the second confirming the country. With 120 seconds, it takes 17 turns. It plans from the start to check the end of a 101-minute video, finds a horse-meat scene in the captions, and at first takes the meat in the final frames for horse meat as well. It then re-checks the captions of those minutes, finds a game-meat stall whose menu lists deer, and answers correctly after 75 seconds. Both answers are correct in all three seeds, while every baseline answers horse meat on the second question in at least one seed.
\begin{table}[t]
  \vspace{-0.1in}
  \centering
  % from figures/scripts/ours_stats.py and figures/scripts/baseline_stats.py (zero-shot: same harness and tools)
\captionof{table}{\textbf{Behavior per question.} Mean over the four benchmarks with Sonnet 5 captions, where zero-shot uses the same harness.}
\label{tab:ours_stats}
\footnotesize
\setlength{\tabcolsep}{3pt}
\begin{tabular*}{\linewidth}{@{\extracolsep{\fill}}llcccc@{}}
\toprule
 & & \multicolumn{4}{c}{Budget (s)} \\
\cmidrule(l){3-6}
Per question & Model & 15 & 30 & 60 & 120 \\
\midrule
\midrule
\multirow{2}{*}{LLM turns} & \ours & 7.2 & 8.9 & 11.2 & 14.1 \\
 & Zero-shot & 2.3 & 2.5 & 2.7 & 3.0 \\
\midrule
\multirow{2}{*}{Caption retrievals} & \ours & 5.3 & 5.9 & 7.2 & 8.8 \\
 & Zero-shot & 1.0 & 1.1 & 1.2 & 1.3 \\
\midrule
\multirow{2}{*}{Frame retrievals} & \ours & 0.9 & 2.0 & 2.9 & 4.2 \\
 & Zero-shot & 0.2 & 0.3 & 0.4 & 0.5 \\
\midrule
\multirow{2}{*}{Output tokens per turn} & \ours & 61 & 86 & 107 & 188 \\
 & Zero-shot & 150 & 166 & 178 & 195 \\
\bottomrule
\end{tabular*}

\end{table}

\subsection{The Simulated Clock}
\label{sec:clock_analysis}

\paragraph{The teacher's clock teaches the wrong pace.}
We train the same student with the same recipe and data size on trajectories whose remaining times come from the teacher's measured API time instead of the simulated clock (\cref{fig:ablation}; all benchmarks in Tab.~S4). This teacher-clock SFT is less accurate than \oursft in 13 of 16 benchmark-budget pairs, by up to 5.8 points on LVBench and 4.7 points on LongVideoBench, and it is forced on 35\% to 57\% of the questions at 120 seconds. Its trajectories were paced at the teacher's speed, so it misjudges how much the student can still do in the time that remains. Training uses the clock fitted on the A100 only. Refits on H100 and H200, for analysis only, follow the hardware specifications (Suppl.~B).

\subsection{Ablations}
\label{sec:ablation}

\paragraph{Comparison with training without a budget.}
We train the same student with the same recipe on teacher trajectories collected without any budget, remaining-time message or deadline, and evaluate it without a budget (\cref{fig:ablation}, top). Depending on the benchmark, this budget-free model takes 76 to 97 seconds per question on average and reaches the 50-turn cap on 29\% to 54\% of the questions. At 120 seconds with Qwen3-VL-8B captions, \oursft beats this model on three of the four benchmarks by up to 3.6 points and is within 0.3 points on MLVU, while answering in time. Time-budgeted training thus loses no accuracy at long budgets and can even beat the budget-free recipe.

\paragraph{Effect of the grounding judge and the reward.}
\Cref{fig:ablation} (bottom) and Tab.~S4 compare GRPO with the grounding judge to the same GRPO run without it and to a plain GRPO that rewards only correct answers and keeps every group (Qwen3-VL-8B captions, three seeds). The judge improves accuracy on LVBench by 1.6 to 3.2 points, on LongVideoBench by 2.2 to 5.3 points and on MLVU by 2.5 to 3.6 points, and is on par on Video-MME ($-0.9$ to $+0.8$). Plain GRPO learns to search until the deadline: it is forced on 32\% to 44\% of the questions at 15 seconds and on more than 90\% at 120 seconds, and its accuracy falls at long budgets, to 53.2\% on LVBench at 120 seconds, 10.6 points below grounded GRPO and 7.0 points below its own SFT initialization. Our reward thus prevents this collapse, and the judge adds gains on three benchmarks.
\begin{table}[t]
  \vspace{-0.1in}
  \centering
    \begin{minipage}[t]{\linewidth}
  \centering
  \captionof{table}{\textbf{Caption memories at test time.} Mean accuracy in percent over the four benchmarks.}
  \label{tab:transfer}
  \footnotesize
  \renewcommand{\arraystretch}{0.85}
  \setlength{\tabcolsep}{4pt}
  \begin{tabular*}{\linewidth}{@{\extracolsep{\fill}}l cccc@{}}
  \toprule
   & \multicolumn{4}{c}{Budget (s)} \\
  \cmidrule{2-5}
  Caption memory & 15 & 30 & 60 & 120 \\
  \midrule
  \midrule
  Qwen3-VL-8B (train) & 58.5 & 60.9 & 63.4 & 65.5 \\
  Qwen3.5-27B & 60.4 & 63.5 & 65.2 & 67.5 \\
  GPT-6.1 Sol & 60.4 & 63.1 & 66.1 & 67.3 \\
  Claude Sonnet 5 & 60.7 & 63.8 & 66.1 & 67.7 \\
  \bottomrule
  \end{tabular*}
  \end{minipage}

  \vspace{-9pt}
    \begin{minipage}[t]{\linewidth}
  \centering
  \captionof{table}{\textbf{Real GPUs.} LVBench accuracy in percent with Sonnet 5 captions, where TP2 runs one model on two GPUs.}
  \label{tab:hw}
  \footnotesize
  \renewcommand{\arraystretch}{0.85}
  \setlength{\tabcolsep}{4pt}
  \begin{tabular*}{\linewidth}{@{\extracolsep{\fill}}l cccc@{}}
  \toprule
   & \multicolumn{4}{c}{Budget (s)} \\
  \cmidrule{2-5}
  GPU & 15 & 30 & 60 & 120 \\
  \midrule
  \midrule
  A100-80GB & 58.3 & 61.9 & 64.6 & 65.9 \\
  A100-40GB (TP2) & 58.8 & 61.7 & 64.4 & 66.2 \\
  H100 80GB & 60.5 & 62.9 & 64.3 & 66.8 \\
  H200 141GB & 60.6 & 63.6 & 64.6 & 65.9 \\
  \bottomrule
  \end{tabular*}
  \end{minipage}

\end{table}

\paragraph{Caption model.}
The policy was trained only with Qwen3-VL-8B captions. Switching to captions from GPT-6.1 Sol or Qwen3.5-27B (\cref{tab:transfer} and Tab.~S5) improves \ours in 31 of 32 benchmark-budget pairs, by up to 4.0 points, and brings it within 2.3 points of the Sonnet 5 memory, which it exceeds in 10 of them. The policy transfers to unseen captioners and gains from better ones without retraining.

\subsection{Robustness to Hardware Settings}
\label{sec:hw_robust}
\Cref{tab:hw} runs \ours, trained only with the A100-80GB clock, on other GPUs without retraining (LVBench, Sonnet 5 captions; other benchmarks in Tab.~S5). On every GPU, its accuracy at 60 and 120 seconds stays within 1 point of the A100-80GB. The faster H100 and H200 are 2.2 to 2.3 points more accurate at 15 seconds, since they fit more turns into the same budget, and the A100-40GB, which splits the model over two GPUs, stays within 0.5 points of the A100-80GB at every budget. The policy thus follows the remaining time it is given rather than a memorized latency profile.

\section{Conclusion}
\label{sec:conclusion}

We introduced time-budgeted long video question answering, in which an agent must answer within a user-specified wall-clock budget, and showed that current agents often fail to answer in time and lose accuracy when forced to answer at the deadline. \ours addresses this with a harness that reports the remaining time, SFT on teacher trajectories timed by a simulated student clock, and Time-Budgeted GRPO with a grounding judge. It learns to adapt its strategy to the budget, relying on light caption searches when time is short and on more turns, frame checks and longer reasoning when time is ample. As a result, it is the most accurate method at every budget on four long video benchmarks while answering in time on at least 97\% of the questions, and it transfers to other caption models and GPUs without retraining. We hope this setting encourages video agents that treat the user's time as part of the task.

\ifdefined\arxivversion\else% LLM Usage Statement (required by the CVPR 2027 author guidelines; not counted toward the page limit).
% Confirmed by the authors (ideation and claims are the authors' own).
\section*{LLM Usage Statement}

LLMs are part of the system we study. Kimi K3 is the teacher that generates the SFT trajectories, Claude Opus 5.5 is the grounding judge of Time-Budgeted GRPO, and Qwen3-VL-8B, Qwen3.5-27B, GPT-6.1 Sol and Claude Sonnet 5 caption the videos, as described in \cref{sec:method,sec:exp}. Separately, we used Claude Code, an LLM coding assistant, to write and debug experiment, evaluation and plotting code, to help lay out figures, and to edit the text of the paper for clarity and grammar. The research questions, method, experimental design and claims are the authors' own, and the authors checked all generated code, numbers and text and take full responsibility for the content.
\fi
{
    \small
    \bibliographystyle{ieeenat_fullname}
    \bibliography{main}

@inproceedings{ref1,
  author    = {Weihan Wang and Zehai He and Wenyi Hong and Yean Cheng and Xiaohan Zhang and Ji Qi and Ming Ding and Xiaotao Gu and Shiyu Huang and Bin Xu and Yuxiao Dong and Jie Tang},
  title     = {{LVBench}: An Extreme Long Video Understanding Benchmark},
  booktitle = {Proceedings of the IEEE/CVF International Conference on Computer Vision (ICCV)},
  year      = {2025}
}

@inproceedings{ref2,
  author    = {Chaoyou Fu and Yuhan Dai and Yongdong Luo and Lei Li and Shuhuai Ren and Renrui Zhang and Zihan Wang and Chenyu Zhou and Yunhang Shen and Mengdan Zhang and others},
  title     = {{Video-MME}: The First-Ever Comprehensive Evaluation Benchmark of Multi-modal {LLMs} in Video Analysis},
  booktitle = {Proceedings of the IEEE/CVF Conference on Computer Vision and Pattern Recognition (CVPR)},
  year      = {2025}
}

@inproceedings{ref3,
  author    = {Jihao Qiu and Lingxi Xie and Xinyue Huo and Qi Tian and Qixiang Ye},
  title     = {{LongVideo-R1}: Smart Navigation for Low-cost Long Video Understanding},
  booktitle = {Proceedings of the IEEE/CVF Conference on Computer Vision and Pattern Recognition (CVPR)},
  year      = {2026}
}

@inproceedings{ref4,
  author    = {Chenhao Qiu and Yechao Zhang and Xin Luo and Shien Song and Xusheng Liu},
  title     = {{VideoSEAL}: Mitigating Evidence Misalignment in Agentic Long Video Understanding by Decoupling Answer Authority},
  booktitle = {International Conference on Machine Learning (ICML)},
  year      = {2026}
}

@article{ref5,
  author  = {Shuai Bai and Yuxuan Cai and Ruizhe Chen and Keqin Chen and Xionghui Chen and Zesen Cheng and Lianghao Deng and Wei Ding and Chang Gao and Chunjiang Ge and others},
  title   = {{Qwen3-VL} Technical Report},
  journal = {arXiv preprint arXiv:2511.21631},
  year    = {2025}
}

@article{ref6,
  author  = {Zhihong Shao and Peiyi Wang and Qihao Zhu and Runxin Xu and Junxiao Song and Xiao Bi and Haowei Zhang and Mingchuan Zhang and Y. K. Li and Y. Wu and Daya Guo},
  title   = {{DeepSeekMath}: Pushing the Limits of Mathematical Reasoning in Open Language Models},
  journal = {arXiv preprint arXiv:2402.03300},
  year    = {2024}
}

@article{ref7,
  author  = {{Kimi Team}},
  title   = {{Kimi K3}: Open Frontier Intelligence},
  journal = {arXiv preprint arXiv:2607.24653},
  year    = {2026}
}

@inproceedings{ref8,
  author    = {Haoning Wu and Dongxu Li and Bei Chen and Junnan Li},
  title     = {{LongVideoBench}: A Benchmark for Long-context Interleaved Video-Language Understanding},
  booktitle = {Advances in Neural Information Processing Systems (NeurIPS), Datasets and Benchmarks Track},
  year      = {2024}
}

@inproceedings{ref9,
  author    = {Woosuk Kwon and Zhuohan Li and Siyuan Zhuang and Ying Sheng and Lianmin Zheng and Cody Hao Yu and Joseph E. Gonzalez and Hao Zhang and Ion Stoica},
  title     = {Efficient Memory Management for Large Language Model Serving with {PagedAttention}},
  booktitle = {Proceedings of the ACM SIGOPS Symposium on Operating Systems Principles (SOSP)},
  year      = {2023}
}

@inproceedings{ref10,
  author    = {Zichen Liu and Changyu Chen and Wenjun Li and Penghui Qi and Tianyu Pang and Chao Du and Wee Sun Lee and Min Lin},
  title     = {Understanding {R1-Zero}-Like Training: A Critical Perspective},
  booktitle = {Conference on Language Modeling (COLM)},
  year      = {2025}
}

@inproceedings{ref11,
  author    = {Qiying Yu and Zheng Zhang and Ruofei Zhu and Yufeng Yuan and Xiaochen Zuo and Yu Yue and Weinan Dai and Tiantian Fan and Gaohong Liu and Juncai Liu and LingJun Liu and Xin Liu and Haibin Lin and Zhiqi Lin and Bole Ma and Guangming Sheng and Yuxuan Tong and Chi Zhang and Mofan Zhang and Ru Zhang and Wang Zhang and Hang Zhu and Jinhua Zhu and Jiaze Chen and Jiangjie Chen and Chengyi Wang and Hongli Yu and Yuxuan Song and Xiangpeng Wei and Hao Zhou and Jingjing Liu and Wei-Ying Ma and Ya-Qin Zhang and Lin Yan and Yonghui Wu and Mingxuan Wang},
  title     = {{DAPO}: An Open-Source {LLM} Reinforcement Learning System at Scale},
  booktitle = {Advances in Neural Information Processing Systems (NeurIPS)},
  year      = {2025}
}

@inproceedings{ref12,
  author    = {Xiaoyi Zhang and Zhaoyang Jia and Zongyu Guo and Jiahao Li and Bin Li and Houqiang Li and Yan Lu},
  title     = {{Deep Video Discovery}: Agentic Search with Tool Use for Long-form Video Understanding},
  booktitle = {Advances in Neural Information Processing Systems (NeurIPS)},
  year      = {2025}
}

@inproceedings{ref13,
  author    = {Yufei Yin and Qianke Meng and Minghao Chen and Jiajun Ding and Zhenwei Shao and Zhou Yu},
  title     = {{VideoARM}: Agentic Reasoning over Hierarchical Memory for Long-Form Video Understanding},
  booktitle = {Proceedings of the IEEE/CVF Conference on Computer Vision and Pattern Recognition (CVPR)},
  year      = {2026}
}

@inproceedings{ref14,
  author    = {Jingyang Lin and Jialian Wu and Jiang Liu and Ximeng Sun and Ze Wang and Xiaodong Yu and Jiebo Luo and Zicheng Liu and Emad Barsoum},
  title     = {{VideoSeek}: Long-Horizon Video Agent with Tool-Guided Seeking},
  booktitle = {Proceedings of the IEEE/CVF Conference on Computer Vision and Pattern Recognition (CVPR)},
  year      = {2026}
}

@article{ref15,
  author  = {An Yang and Anfeng Li and Baosong Yang and Beichen Zhang and Binyuan Hui and Bo Zheng and Bowen Yu and Chang Gao and Chengen Huang and Chenxu Lv and others},
  title   = {{Qwen3} Technical Report},
  journal = {arXiv preprint arXiv:2505.09388},
  year    = {2025}
}

@article{ref16,
  author  = {{DeepSeek-AI}},
  title   = {{DeepSeek-V3.2}: Pushing the Frontier of Open Large Language Models},
  journal = {arXiv preprint arXiv:2512.02556},
  year    = {2025}
}

@article{ref17,
  author  = {{Kimi Team}},
  title   = {{Kimi K2.5}: Visual Agentic Intelligence},
  journal = {arXiv preprint arXiv:2602.02276},
  year    = {2026}
}

@misc{ref19,
  author       = {{Anthropic}},
  title        = {{Claude Sonnet 5} System Card},
  howpublished = {\url{https://www.anthropic.com/claude-sonnet-5-system-card}},
  year         = {2026}
}

@article{ref20,
  author  = {Florian H{\"o}nicke and Michael G{\"u}nther and Andreas Koukounas and Mohammad Kalim Akram and Saba Sturua and Han Xiao},
  title   = {{jina-embeddings-v5-omni}: Geometry-preserving Embeddings via Locked Aligned Towers},
  journal = {arXiv preprint arXiv:2605.08384},
  year    = {2026}
}

@inproceedings{ref21,
  author    = {Kirolos Ataallah and Eslam Mohamed Bakr and Mahmoud Ahmed and Chenhui Gou and Khushbu Pahwa and Jian Ding and Mohamed Elhoseiny},
  title     = {{InfiniBench}: A Benchmark for Large Multi-Modal Models in Long-Form Movies and {TV} Shows},
  booktitle = {Proceedings of the Conference on Empirical Methods in Natural Language Processing (EMNLP)},
  year      = {2025}
}

@inproceedings{ref22,
  author    = {David Ma and Huaqing Yuan and Xingjian Wang and Qianbo Zang and Tianci Liu and Xinyang He and Yanbin Wei and Jiawei Guo and Ni, Jiahui and Zhenzhu Yang and Meng Cao and Shanghaoran Quan and Yizhi Li and Wangchunshu Zhou and Jiaheng Liu and Wenhao Huang and Ge Zhang and Shiwen Ni and Xiaojie Jin},
  title     = {{ScaleLong}: A Multi-Timescale Benchmark for Long Video Understanding},
  booktitle = {International Conference on Learning Representations (ICLR)},
  year      = {2026}
}

@inproceedings{ref23,
  author    = {Jinhui Ye and Zihan Wang and Haosen Sun and Keshigeyan Chandrasegaran and Zane Durante and Cristobal Eyzaguirre and Yonatan Bisk and Juan Carlos Niebles and Ehsan Adeli and Li Fei-Fei and Jiajun Wu and Manling Li},
  title     = {{T*}: Re-thinking Temporal Search for Long-Form Video Understanding},
  booktitle = {Proceedings of the IEEE/CVF Conference on Computer Vision and Pattern Recognition (CVPR)},
  year      = {2025}
}

@inproceedings{ref24,
  author    = {Guangming Sheng and Chi Zhang and Zilingfeng Ye and Xibin Wu and Wang Zhang and Ru Zhang and Yanghua Peng and Haibin Lin and Chuan Wu},
  title     = {{HybridFlow}: A Flexible and Efficient {RLHF} Framework},
  booktitle = {Proceedings of the European Conference on Computer Systems (EuroSys)},
  year      = {2025}
}

@inproceedings{ref25,
  author    = {Xiaohan Wang and Yuhui Zhang and Orr Zohar and Serena Yeung-Levy},
  title     = {{VideoAgent}: Long-form Video Understanding with Large Language Model as Agent},
  booktitle = {Proceedings of the European Conference on Computer Vision (ECCV)},
  year      = {2024}
}

@inproceedings{ref26,
  author    = {Yue Fan and Xiaojian Ma and Rujie Wu and Yuntao Du and Jiaqi Li and Zhi Gao and Qing Li},
  title     = {{VideoAgent}: A Memory-augmented Multimodal Agent for Video Understanding},
  booktitle = {Proceedings of the European Conference on Computer Vision (ECCV)},
  year      = {2024}
}

@inproceedings{ref27,
  author    = {Enxin Song and Wenhao Chai and Guanhong Wang and Yucheng Zhang and Haoyang Zhou and Feiyang Wu and Haozhe Chi and Xun Guo and Tian Ye and Yanting Zhang and others},
  title     = {{MovieChat}: From Dense Token to Sparse Memory for Long Video Understanding},
  booktitle = {Proceedings of the IEEE/CVF Conference on Computer Vision and Pattern Recognition (CVPR)},
  year      = {2024}
}

@inproceedings{ref28,
  author    = {Ce Zhang and Taixi Lu and Md Mohaiminul Islam and Ziyang Wang and Shoubin Yu and Mohit Bansal and Gedas Bertasius},
  title     = {A Simple {LLM} Framework for Long-Range Video Question-Answering},
  booktitle = {Proceedings of the Conference on Empirical Methods in Natural Language Processing (EMNLP)},
  year      = {2024}
}

@inproceedings{ref29,
  author    = {Ziyang Wang and Shoubin Yu and Elias Stengel-Eskin and Jaehong Yoon and Feng Cheng and Gedas Bertasius and Mohit Bansal},
  title     = {{VideoTree}: Adaptive Tree-based Video Representation for {LLM} Reasoning on Long Videos},
  booktitle = {Proceedings of the IEEE/CVF Conference on Computer Vision and Pattern Recognition (CVPR)},
  year      = {2025}
}

@inproceedings{ref30,
  author    = {Ziyu Ma and Chenhui Gou and Hengcan Shi and Bin Sun and Shutao Li and Hamid Rezatofighi and Jianfei Cai},
  title     = {{DrVideo}: Document Retrieval Based Long Video Understanding},
  booktitle = {Proceedings of the IEEE/CVF Conference on Computer Vision and Pattern Recognition (CVPR)},
  year      = {2025}
}

@inproceedings{ref31,
  author    = {Yongdong Luo and Xiawu Zheng and Guilin Li and Shukang Yin and Haojia Lin and Chaoyou Fu and Jinfa Huang and Jiayi Ji and Fei Chao and Jiebo Luo and Rongrong Ji},
  title     = {{Video-RAG}: Visually-aligned Retrieval-Augmented Long Video Comprehension},
  booktitle = {Advances in Neural Information Processing Systems (NeurIPS)},
  year      = {2025}
}

@inproceedings{ref32,
  author    = {Woongyeong Yeo and Kangsan Kim and Jaehong Yoon and Sung Ju Hwang},
  title     = {{WorldMM}: Dynamic Multimodal Memory Agent for Long Video Reasoning},
  booktitle = {Proceedings of the IEEE/CVF Conference on Computer Vision and Pattern Recognition (CVPR)},
  year      = {2026}
}

@inproceedings{ref33,
  author    = {Linghao Meng and Qiankun Li and Junyuan Mao and Pujin Liao and Zhicheng He and Enbo Zhang and Kun Wang and Yang Liu and Huazhu Fu and Yueming Jin},
  title     = {Reasoning with Memory: A Temporal Granularity-Adaptive Framework for Training-Free Long Video Understanding},
  booktitle = {Proceedings of the European Conference on Computer Vision (ECCV)},
  year      = {2026}
}

@inproceedings{ref34,
  author    = {Yifan Jiang and Yueying Wang and Rui Zhao and Toufiq Parag and Zhimin Chen and Zhenyu Liao and Jayakrishnan Unnikrishnan},
  title     = {{VideoP2R}: Video Understanding from Perception to Reasoning},
  booktitle = {Findings of the IEEE/CVF Conference on Computer Vision and Pattern Recognition (CVPR)},
  year      = {2026}
}

@inproceedings{ref35,
  author    = {Kaituo Feng and Kaixiong Gong and Bohao Li and Zonghao Guo and Yibing Wang and Tianshuo Peng and Junfei Wu and Xiaoying Zhang and Benyou Wang and Xiangyu Yue},
  title     = {{Video-R1}: Reinforcing Video Reasoning in {MLLMs}},
  booktitle = {Advances in Neural Information Processing Systems (NeurIPS)},
  year      = {2025}
}

@article{ref36,
  author  = {Xinhao Li and Ziang Yan and Desen Meng and Lu Dong and Xiangyu Zeng and Yinan He and Yali Wang and Yu Qiao and Yi Wang and Limin Wang},
  title   = {{VideoChat-R1}: Enhancing Spatio-Temporal Perception via Reinforcement Fine-Tuning},
  journal = {arXiv preprint arXiv:2504.06958},
  year    = {2025}
}

@inproceedings{ref37,
  author    = {Yukang Chen and Wei Huang and Baifeng Shi and Qinghao Hu and Hanrong Ye and Ligeng Zhu and Zhijian Liu and Pavlo Molchanov and Jan Kautz and Xiaojuan Qi and others},
  title     = {Scaling {RL} to Long Videos},
  booktitle = {Advances in Neural Information Processing Systems (NeurIPS)},
  year      = {2025}
}

@inproceedings{ref38,
  author    = {Huaying Yuan and Zheng Liu and Junjie Zhou and Hongjin Qian and Yan Shu and Nicu Sebe and Ji-Rong Wen and Zhicheng Dou},
  title     = {{VideoExplorer}: Advancing Long-Horizon Video Understanding via Hierarchical Orchestration},
  booktitle = {Proceedings of the ACM SIGKDD Conference on Knowledge Discovery and Data Mining (KDD)},
  year      = {2026}
}

@inproceedings{ref39,
  author    = {Haoji Zhang and Xin Gu and Jiawen Li and Chixiang Ma and Sule Bai and Chubin Zhang and Bowen Zhang and Zhichao Zhou and Dongliang He and Yansong Tang},
  title     = {Thinking With Videos: Multimodal Tool-Augmented Reinforcement Learning for Long Video Reasoning},
  booktitle = {Proceedings of the IEEE/CVF Conference on Computer Vision and Pattern Recognition (CVPR)},
  year      = {2026}
}

@article{ref40,
  author  = {Shulin Tian and Ruiqi Wang and Hongming Guo and Penghao Wu and Yuhao Dong and Xiuying Wang and Jingkang Yang and Hao Zhang and Hongyuan Zhu and Ziwei Liu},
  title   = {{Ego-R1}: Agentic Chain-of-Tool-Thought for Ultra-Long Egocentric Video Reasoning},
  journal = {IEEE Transactions on Pattern Analysis and Machine Intelligence (TPAMI)},
  volume  = {48},
  number  = {10},
  pages   = {12116--12131},
  year    = {2026}
}

@inproceedings{ref41,
  author    = {Yuan Xie and Tianshui Chen and Zheng Ge and Lionel Ni},
  title     = {{Video-MTR}: Reinforced Multi-Turn Reasoning for Long Video Understanding},
  booktitle = {International Conference on Machine Learning (ICML)},
  year      = {2026}
}

@article{ref42,
  author  = {Haonan Ge and Yiwei Wang and Kai-Wei Chang and Hang Wu and Yujun Cai},
  title   = {{FrameMind}: Frame-Interleaved Video Reasoning via Reinforcement Learning},
  journal = {arXiv preprint arXiv:2509.24008},
  year    = {2025}
}

@article{ref43,
  author  = {Shenghao Fu and Qize Yang and Yuan-Ming Li and Xihan Wei and Xiaohua Xie and Wei-Shi Zheng},
  title   = {{LOVE-R1}: Advancing Long Video Understanding with an Adaptive Zoom-in Mechanism via Multi-Step Reasoning},
  journal = {arXiv preprint arXiv:2509.24786},
  year    = {2025}
}

@inproceedings{ref44,
  author    = {Yang Ding and Xin Lai and Yizhen Zhang and Wei Li and Ruihang Chu and Yujiu Yang},
  title     = {{VideoZoomer}: Reinforcement-Learned Temporal Focusing for Long Video Reasoning},
  booktitle = {International Conference on Learning Representations (ICLR)},
  year      = {2026}
}

@inproceedings{ref45,
  author    = {Xingyu Chen and Jiahao Xu and Tian Liang and Zhiwei He and Jianhui Pang and Dian Yu and Linfeng Song and Qiuzhi Liu and Mengfei Zhou and Zhuosheng Zhang and Rui Wang and Zhaopeng Tu and Haitao Mi and Dong Yu},
  title     = {Do {NOT} Think That Much for 2+3=? On the Overthinking of Long Reasoning Models},
  booktitle = {International Conference on Machine Learning (ICML)},
  year      = {2025}
}

@inproceedings{ref46,
  author    = {Niklas Muennighoff and Zitong Yang and Weijia Shi and Xiang Lisa Li and Li Fei-Fei and Hannaneh Hajishirzi and Luke Zettlemoyer and Percy Liang and Emmanuel Cand{\`e}s and Tatsunori Hashimoto},
  title     = {{s1}: Simple Test-Time Scaling},
  booktitle = {Proceedings of the Conference on Empirical Methods in Natural Language Processing (EMNLP)},
  year      = {2025}
}

@inproceedings{ref47,
  author    = {Pranjal Aggarwal and Sean Welleck},
  title     = {{L1}: Controlling How Long A Reasoning Model Thinks With Reinforcement Learning},
  booktitle = {Conference on Language Modeling (COLM)},
  year      = {2025}
}

@inproceedings{ref48,
  author    = {Yuanhang Zheng and Peng Li and Ming Yan and Ji Zhang and Fei Huang and Yang Liu},
  title     = {Budget-Constrained Tool Learning with Planning},
  booktitle = {Findings of the Association for Computational Linguistics (ACL)},
  year      = {2024}
}

@inproceedings{ref49,
  author    = {Cheng Qian and Emre Can Acikgoz and Hongru Wang and Xiusi Chen and Avirup Sil and Dilek Hakkani-T{\"u}r and Gokhan Tur and Heng Ji},
  title     = {{SMART}: Self-Aware Agent for Tool Overuse Mitigation},
  booktitle = {Findings of the Association for Computational Linguistics (ACL)},
  year      = {2025}
}

@inproceedings{ref50,
  author    = {Tengxiao Liu and Zifeng Wang and Jin Miao and I-Hung Hsu and Jun Yan and Jiefeng Chen and Rujun Han and Fangyuan Xu and Yanfei Chen and Ke Jiang and others},
  title     = {Budget-Aware Tool Use Enables Effective Agent Scaling},
  booktitle = {Conference on Language Modeling (COLM)},
  year      = {2026}
}

@article{ref51,
  author  = {Yiming Du and Chenghao Liu and Zhiyuan Liu and Fangxing Zheng and Zhao Wang and Junnan Nie and Songfang Huang},
  title   = {{CASE}: Cost-Aware Stopping for Efficient Long-Video Agents},
  journal = {arXiv preprint arXiv:2610.05400},
  year    = {2026}
}

@inproceedings{ref52,
  author    = {Yichuan Ma and Linyang Li and Yongkang Chen and Peiji Li and Xiaozhe Li and Qipeng Guo and Dahua Lin and Kai Chen},
  title     = {{Timely Machine}: Awareness of Time Makes Test-Time Scaling Agentic},
  booktitle = {Proceedings of the Annual Meeting of the Association for Computational Linguistics (ACL)},
  year      = {2026}
}

@inproceedings{ref53,
  author    = {Aaron Wang and Neelabh Madan and Vlad Sobal and Matthew Trager and Michael Kleinman and Elman Mansimov and Wei Xia and Stefano Soatto},
  title     = {{On the Clock}: Towards Punctual and Productive Time-Budgeted {AI} Agents},
  booktitle = {NeurIPS Workshop on Resource-Aware Agentic AI},
  year      = {2026}
}

@inproceedings{ref54,
  author    = {Yeeun Choi and Youngbeom Yoo and Joon-Young Lee and Hyolim Kang and Seon Joo Kim},
  title     = {Keep It Simple: Multi-Key Episodic Memory Retrieval for Ultra-Long Video Understanding},
  booktitle = {Proceedings of the European Conference on Computer Vision (ECCV)},
  year      = {2026}
}

@inproceedings{ref55,
  author    = {Ce Zhang and Ziyang Wang and Yulu Pan and Oluwatumininu Oguntola and Pranav Wagh and Qiyu Wu and Hiromi Wakaki and Mohit Bansal and Gedas Bertasius},
  title     = {Searching Videos as Trees: Self-Correcting Agents for Grounded Long Video {QA}},
  booktitle = {Advances in Neural Information Processing Systems (NeurIPS)},
  year      = {2026}
}

@inproceedings{ref56,
  author    = {Xiangyu Zeng and Zhiqiu Zhang and Yuhan Zhu and Xinhao Li and Zikang Wang and Changlian Ma and Qingyu Zhang and Zizheng Huang and Kun Ouyang and Tianxiang Jiang and Ziang Yan and Yi Wang and Hongjie Zhang and Yali Wang and Limin Wang},
  title     = {{Video-o3}: Native Interleaved Clue Seeking for Long Video Multi-Hop Reasoning},
  booktitle = {International Conference on Machine Learning (ICML)},
  year      = {2026}
}

@inproceedings{ref57,
  author    = {Penghui Qi and Zichen Liu and Tianyu Pang and Chao Du and Wee Sun Lee and Min Lin},
  title     = {Optimizing Anytime Reasoning via Budget Relative Policy Optimization},
  booktitle = {Advances in Neural Information Processing Systems (NeurIPS)},
  year      = {2025}
}

@inproceedings{ref58,
  author    = {Zhuoyan Xu and Khoi Duc Nguyen and Preeti Mukherjee and Saurabh Bagchi and Somali Chaterji and Yingyu Liang and Yin Li},
  title     = {Learning to Inference Adaptively for Multimodal Large Language Models},
  booktitle = {Proceedings of the IEEE/CVF International Conference on Computer Vision (ICCV)},
  year      = {2025}
}

@inproceedings{ref59,
  author    = {Yule Wen and Yixin Ye and Yanzhe Zhang and Diyi Yang and Hao Zhu},
  title     = {Real-Time Reasoning Agents in Evolving Environments},
  booktitle = {International Conference on Learning Representations (ICLR)},
  year      = {2026}
}

@inproceedings{ref61,
  author    = {Guo Chen and Yicheng Liu and Yifei Huang and Baoqi Pei and Jilan Xu and Yuping He and Tong Lu and Yali Wang and Limin Wang},
  title     = {{CG-Bench}: Clue-grounded Question Answering Benchmark for Long Video Understanding},
  booktitle = {International Conference on Learning Representations (ICLR)},
  year      = {2025}
}

@inproceedings{ref62,
  author    = {Junjie Zhou and Yan Shu and Bo Zhao and Boya Wu and Zhengyang Liang and Shitao Xiao and Minghao Qin and Xi Yang and Yongping Xiong and Bo Zhang and Tiejun Huang and Zheng Liu},
  title     = {{MLVU}: Benchmarking Multi-task Long Video Understanding},
  booktitle = {Proceedings of the IEEE/CVF Conference on Computer Vision and Pattern Recognition (CVPR)},
  year      = {2025}
}

@inproceedings{gupta2026ville,
  title={{ViLL-E}: Video {LLM} Embeddings for Retrieval},
  author={Gupta, Rohit and Unnikrishnan, Jayakrishnan and Fei, Fan and Liu, Sheng and Tran, Son and Shah, Mubarak},
  booktitle={Proceedings of the 64th Annual Meeting of the Association for Computational Linguistics (Volume 1: Long Papers)},
  pages={43239--43258},
  year={2026},
  doi={10.18653/v1/2026.acl-long.2003}
}

@inproceedings{jeong2025videorag,
  author = {Soyeong Jeong and Kangsan Kim and Jinheon Baek and Sung Ju Hwang},
  title = {{VideoRAG}: Retrieval-Augmented Generation over Video Corpus},
  booktitle = {Findings of the Association for Computational Linguistics: ACL 2025},
  pages = {21278--21298},
  doi = {10.18653/v1/2025.findings-acl.1096},
  year = {2025}
}

@inproceedings{yeo2026universalrag,
  author = {Woongyeong Yeo and Kangsan Kim and Soyeong Jeong and Jinheon Baek and Sung Ju Hwang},
  title = {{UniversalRAG}: Retrieval-Augmented Generation over Corpora of Diverse Modalities and Granularities},
  booktitle = {Proceedings of the 64th Annual Meeting of the Association for Computational Linguistics (Volume 1: Long Papers)},
  pages = {3843--3871},
  doi = {10.18653/v1/2026.acl-long.177},
  year = {2026}
}

@article{kim2026maegoqa,
  author = {Kangsan Kim and Yanlai Yang and Suji Kim and Woongyeong Yeo and Youngwan Lee and Mengye Ren and Sung Ju Hwang},
  title = {{MA-EgoQA}: Question Answering over Egocentric Videos from Multiple Embodied Agents},
  journal = {arXiv preprint arXiv:2603.09827},
  year = {2026}
}

@inproceedings{kim2025videoicl,
  author = {Kangsan Kim and Geon Park and Youngwan Lee and Woongyeong Yeo and Sung Ju Hwang},
  title = {{VideoICL}: Confidence-based Iterative In-context Learning for Out-of-Distribution Video Understanding},
  booktitle = {Proceedings of the IEEE/CVF Conference on Computer Vision and Pattern Recognition (CVPR)},
  year = {2025}
}
}

\clearpage
\ifdefined\arxivversion\else\setcounter{page}{1}\fi % arXiv: continuous page numbers
\maketitlesupplementary
\raggedbottom
\appendix
\renewcommand{\thetable}{S\arabic{table}}
\renewcommand{\thefigure}{S\arabic{figure}}
\setcounter{table}{0}
\setcounter{figure}{0}

% Contents of the supplement only (hand-written: lists no main-paper section and needs no extra package).
\newcommand{\suppTocGroup}[1]{\par\smallskip\noindent{\bfseries #1}\par\nopagebreak}
\newcommand{\supptocline}[3]{\par\noindent\hspace*{0.8em}\hbox to 1.7em{#1.\hfil}\hyperref[#2]{#3}\nobreak\dotfill\nobreak\hbox to 1.6em{\hfil\pageref{#2}}\par}
\section*{Contents}
{\small
  \suppTocGroup{Implementation details}
  \supptocline{A}{sec:supp_train}{Training Details}
  \supptocline{B}{sec:supp_hw}{Latency Model Across Hardware}
  \supptocline{C}{sec:supp_delay}{Delay Between the Deadline and the Forced Answer}
  \supptocline{D}{sec:supp_baselines}{Baseline Details}
  \suppTocGroup{Additional results}
  \supptocline{E}{sec:supp_std}{Per-Benchmark Results with Standard Deviations}
  \supptocline{F}{sec:supp_usage}{Budget Usage}
  \supptocline{G}{sec:supp_time_breakdown}{Where the Time Goes}
  \supptocline{H}{sec:supp_category}{Gains per Question Type}
  \supptocline{I}{sec:supp_sweep}{Evaluation on Out-of-Domain Time Budgets}
  \supptocline{J}{sec:supp_grpo_curves}{GRPO Training Curves}
  \suppTocGroup{Behavior analysis}
  \supptocline{K}{sec:supp_grpo_behavior}{What the Time Reward and the Judge Teach}
  \supptocline{L}{sec:supp_longer}{Using a Longer Budget}
  \supptocline{M}{sec:supp_luck}{Are Correct Answers Grounded?}
  \supptocline{N}{sec:supp_cases}{Case Studies}
  \suppTocGroup{Prompts and limitations}
  \supptocline{O}{sec:supp_prompts}{Prompts}
  \supptocline{P}{sec:supp_limits}{Limitations}
}\par\medskip

\section{Training Details}
\label{sec:supp_train}

\begin{figure*}[t]
  \centering
  \begin{minipage}[t]{0.485\textwidth}
    \vspace{0pt}\centering
    \includegraphics[width=\linewidth]{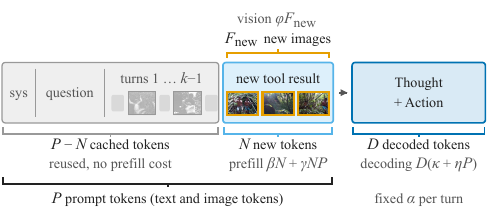}
    \caption{\textbf{Quantities of one turn used by the latency model (\cref{eq:latency}).} The prompt has $P$ tokens, of which the last $N$ are not covered by the prefix cache. The turn adds $F_{\mathrm{new}}$ new images and decodes $D$ tokens, each of which reads the weights and the $P$-token KV cache.}
    \label{fig:latency}
  \end{minipage}\hfill
  \begin{minipage}[t]{0.485\textwidth}
    \vspace{0pt}\centering
    \includegraphics[width=0.88\linewidth]{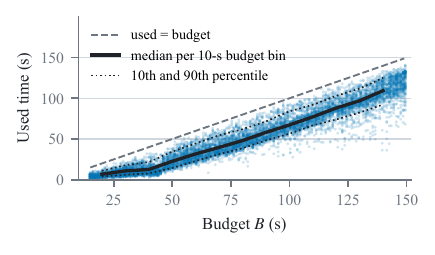}
    \vspace{-9pt}
    \caption{\textbf{Budget against the time used} by each of the 8,751 \oursft training trajectories (Qwen3-VL-8B captions, simulated A100-80GB clock of the student), with the median and the 10th and 90th percentiles per 10-second budget bin.}
    \label{fig:supp_sft_time}
  \end{minipage}
\end{figure*}

\paragraph{Memory.} Captions are embedded with Jina Embeddings v5 in 300-token chunks with stride 150, and retrieved frames are resized to at most 262,144 pixels.

\paragraph{\oursft.} We fine-tune all parameters of Qwen3-VL-8B-Instruct with verl on one node with 8 B300 GPUs for three epochs (408 steps), with a global batch of 64, a learning rate of $10^{-5}$ with cosine decay to 10\% and 3\% warmup, sequence parallelism of 4, and sequences of up to 98,304 tokens. The data contains 8,751 training and 205 validation trajectories on disjoint videos. Budgets range from 15 to 149 seconds. Trajectories first collected with a longer budget were regenerated with a budget in this range, or kept with a smaller budget when they had used at most 90\% of it.

\paragraph{SFT data.} The teacher is Kimi K3. It works with the tools and memory of the student, Qwen3-VL-8B captions with chunk caption retrieval, and every remaining-time message it receives is the budget minus the time the student would have used, measured on the simulated A100 clock. A trajectory is kept only if its final answer is correct and given before the deadline, every turn has a Thought followed by a matching Action, no reply is cut at the token limit or fails to parse, no identical call is repeated, and no Thought mentions the budget guidance of the teacher prompt. A grounding judge then decides whether the answer is grounded in the retrieved evidence. The judge is Claude Opus 5.5, which reads the full trajectory, including every frame the teacher viewed, and we keep a trajectory only if the majority of three votes rules it grounded. GRPO uses the same judge and prompt with one vote per rollout. The 8,751 training trajectories come from CG-Bench (2,751), InfiniBench (3,633, MovieNet films only), LV-Haystack (1,381, its Ego4D part only), ScaleLong (550) and LongVideoDB (436). \Cref{fig:supp_sft_time} compares the budget with the time each trajectory used. On average the teacher uses 60\% of the budget (median 63\%), and only 2.3\% of the training trajectories use more than 90\% of it. For budgets below 45 seconds the median trajectory takes 7 to 13 seconds, and above that the used time grows roughly in proportion to the budget, to a median of 109 seconds for budgets of 135 to 144 seconds.

\paragraph{GRPO.} GRPO starts from the final SFT model and runs on one node with 8 B300 GPUs. Each step samples 32 questions with 8 rollouts each, six at temperature 1 and two with the evaluation decoder (temperature 0.7, top-$p$ 0.8, top-$k$ 20). For the latter, the old log-probabilities are recomputed at temperature 0.7, and rollouts generated by a policy more than one update old receive zero advantage. For the group filter, a rollout is successful if its final answer is correct, given before the deadline or forced, and the judge does not rule it ungrounded. Wrong answers and rollouts that reach the turn cap are unsuccessful, and the format penalty is ignored. We discard groups in which all or none of the eight rollouts are successful, unless their rewards differ: up to 6 of the 32 groups of a step may be all-successful groups that contain a forced, format-penalized or turn-capped rollout, and at most one may be an all-unsuccessful group that contains a format-penalized or turn-capped rollout. The 256 rollouts are split into two mini-batches of 16 questions, giving two policy updates per step with one epoch each. We use a constant learning rate of $10^{-6}$, no warmup, gradient clipping at 1, no KL term and no entropy bonus, with token-mean loss aggregation and dual clipping at 10. The full context is limited to 98,304 tokens and 640 images, with up to 1,024 tokens per turn and a cap of 30 turns. Budgets are drawn in whole seconds from $[15, 60]$, $[60, 120]$ or $[120, 150]$ seconds with probabilities 0.25, 0.45 and 0.30 (\cref{sec:grpo}). The 6,523 training questions come from the same five sources as the SFT data, and a validation set of 600 questions on 225 videos is held out. Each judged rollout adds one call to the frame-aware judge, so to reduce the number of judge calls we train the first 50 steps without it, with every correct answer counted as grounded, and use the judge from step 51 on. The judge gives one vote per judged rollout, whereas the filter of the SFT data takes the majority of three votes. We evaluate the checkpoint after 210 steps, which is about one epoch of the data.

% Defined here (Suppl. A) so that the page-wide table lands on the page after A starts.
\begin{table*}[t]
  \centering
  \caption{\textbf{Coefficients of the latency model per GPU}, fitted on traces of training questions. Speedup is the A100 coefficient divided by that of the GPU; the ratio expected from the specifications (dense bf16 compute for prefill terms, memory bandwidth for decoding terms) is in parentheses, and (--) marks terms with no single specification ratio. Per-turn error is the five-fold cross-validated per-turn error of model time with videos held out.}
  \label{tab:supp_hw}
  \small
  \begin{tabular*}{\textwidth}{@{\extracolsep{\fill}}l ccc cc@{}}
    \toprule
    Term & A100-80GB & H100 & H200 & Speedup H100 & Speedup H200 \\
    \midrule
    \midrule
    $\alpha$ (ms) & 21.5 & 26.6 & 21.0 & 0.81 ($\approx$1) & 1.03 ($\approx$1) \\
    $\lambda$ ($\mu$s per token) & 3.35 & 2.23 & 2.31 & 1.51 (--) & 1.45 (--) \\
    $\beta$ ($\mu$s per token) & 58.2 & 19.4 & 20.6 & 2.99 (3.17) & 2.82 (3.17) \\
    $\gamma$ (ms per 1k $\times$ 1k tokens) & 3.29 & 0.986 & 1.00 & 3.33 (3.17) & 3.28 (3.17) \\
    $\phi$ (s per 32 images) & 0.672 & 0.419 & 0.445 & 1.61 (--) & 1.51 (--) \\
    $\kappa$ (ms per token) & 11.3 & 6.75 & 5.20 & 1.68 (1.64) & 2.18 (2.35) \\
    $\eta$ (ms per 1k $\times$ 1k tokens) & 90.8 & 50.7 & 35.2 & 1.79 (1.64) & 2.58 (2.35) \\
    \midrule
    Per-turn error (\%) & 0.61 & 0.77 & 0.90 & & \\
    \bottomrule
  \end{tabular*}
\end{table*}

\paragraph{Simulated clock.} All models, and the student calls used to fit the clock, are served with vLLM 0.28~\cite{ref9} in bf16 with prefix caching, whose version affects the measured latencies. For tool latencies, $(\mu_0, \mu_1, \mu_2) = (0.143, 0.003, 0.036)$ and $c_{\mathrm{open}} = 0.98$\,s. The caption-search constant $c_{\mathrm{cap}}$ is 0.12\,s for the SFT data and 0.15\,s for GRPO, for which we refit it. GRPO rollouts are timed with this clock. The clock is deterministic, with no noise on model or tool latencies, so a rollout is charged the same time on any training hardware, regardless of its speed or load.

\paragraph{Teacher-clock SFT.} This control keeps the teacher, prompt, tools, memory, filters and training recipe of \oursft and changes the clock used during data collection. Every remaining-time message reports the budget minus the measured time of the teacher's API calls and tools, and the latency table in the teacher prompt is refitted to these measurements. We run the teacher on the question and budget pairs of the \oursft data, retry failed pairs and add new training questions until every combination of source and budget range (15 to 30, 31 to 89 and 90 to 149 seconds) has as many trajectories as in the \oursft data. This gives 8,751 training and 197 validation trajectories. Training uses one node with 8 B300 GPUs, data parallelism 2 and sequence parallelism 4, sequences of up to 98,304 tokens and 408 steps, and we evaluate the checkpoint after 408 steps.

\paragraph{No-budget SFT.} The teacher runs without any budget statement, remaining-time message or deadline, mostly on the training questions of \oursft, and its trajectories pass the same correctness, grounding and format filters. This gives 8,676 training and 211 validation trajectories, including trajectories longer than 50 turns. We train with the recipe of \oursft for 408 steps (about three epochs) on two nodes with 8 A100-80GB GPUs each (data parallelism 4, sequence parallelism 4), so the global batch and the number of samples seen match \oursft. At test time the model receives no budget and no remaining time, and episodes are capped at 50 turns, where the forced-answer instruction of \cref{sec:supp_prompts} is used.

\paragraph{GRPO without the grounding judge.} This is the GRPO run from which \ours branches. It uses the reward of \cref{eq:reward} with $g(\tau) = 1$ for every correct answer, and its group filter counts correct answers instead of correct and grounded ones. Everything else is identical. \ours starts from its checkpoint after step 50, and the run itself continues without the judge to step 210 on one node with 8 B300 GPUs. We evaluate its checkpoint after 210 steps.

\paragraph{Plain GRPO.} Plain GRPO starts from \oursft and samples all eight rollouts of a question at temperature 1, including the forced answer. The reward is 1 if the final answer is correct, whether the policy gave it or it was forced at the deadline, and 0 otherwise. There is no grounding judge, no format, turn-cap or time term, and no group filtering, so groups with equal rewards get zero advantage. The training questions and their order, the budgets, the clock, the optimizer, the clipping and the loss are those of \ours. It runs for 210 steps on one node with 8 B300 GPUs, and we evaluate the checkpoint after 210 steps.

\paragraph{GRPO only.} This run applies the GRPO stage of \ours directly to the zero-shot Qwen3-VL-8B-Instruct, with no SFT stage. The reward, grounding judge, group filter, clock, budgets, rollouts and optimizer are those of \ours, except that the judge, with one vote per rollout, is used from the first step. The 6,523 training questions of \ours were selected with filters that depend on the SFT data and on how often the teacher solved them, so this run uses every approved multiple-choice training question instead, 15,054 questions on 1,726 videos from CG-Bench (6,154), LV-Haystack (3,681, Ego4D only), InfiniBench (2,853, MovieNet films only), ScaleLong (1,651) and LongVideoDB (715). As for all our training data, questions from TV-series sources, from excluded datasets, and on videos or with question texts of the evaluation benchmarks are removed. The run covers exactly one epoch, in which every question is drawn at most once, and ends after step 205, when the remaining questions can no longer fill a step because the group filter discards the groups in which all or none of the rollouts succeed. It runs on two nodes with 8 H200 GPUs each, with the batch of 32 questions and 8 rollouts of \ours, and we evaluate the checkpoint after step 205.

\section{Latency Model Across Hardware}
\label{sec:supp_hw}
\begin{table*}[t]
\centering
\caption{\textbf{Answers forced by the deadline} on LVBench, Video-MME (long), LongVideoBench (long) and MLVU (dev). For each benchmark we report the share of all answers that are forced (\%), the median delay from the deadline to the end-of-sequence token of the forced answer in seconds, and the share of all answers delivered more than one second after the deadline (\%). Shares are over all questions, four budgets and three seeds. Answers forced earlier by the 50-turn cap are excluded.}
\label{tab:supp_delay}
\scriptsize
\setlength{\tabcolsep}{2pt}
\begin{tabular*}{\textwidth}{@{\extracolsep{\fill}}l ccc c ccc c ccc c ccc@{}}
\toprule
 & \multicolumn{3}{c}{LVBench} && \multicolumn{3}{c}{Video-MME (long)} && \multicolumn{3}{c}{LongVideoBench (long)} && \multicolumn{3}{c}{MLVU (dev)} \\
\cmidrule{2-4} \cmidrule{6-8} \cmidrule{10-12} \cmidrule{14-16}
  & Forced  & Median  & $>$1\,s  & & Forced  & Median  & $>$1\,s  & & Forced  & Median  & $>$1\,s & & Forced  & Median  & $>$1\,s \\
  & (\%)  & (s)  & (\%)  & & (\%)  & (s)  & (\%)  & & (\%)  & (s)  & (\%) & & (\%)  & (s)  & (\%) \\
\midrule
\midrule
LongVideo-R1  & 29.3  & 0.06  & 0.00  &   & 21.4  & 0.05  & 0.00  &   & 32.6  & 0.05  & 0.00  &   & 26.3  & 0.05  & 0.00 \\
VideoSEAL  & 34.6  & 0.05  & 0.00  &   & 40.2  & 0.05  & 0.00  &   & 45.4  & 0.06  & 0.00  &   & 37.1  & 0.05  & 0.00 \\
MERIT  & 18.7  & 0.00  & 0.00  &   & 20.2  & 0.00  & 0.00  &   & 17.8  & 0.00  & 0.00  &   & 13.0  & 0.00  & 0.00 \\
VTS  & 85.6  & 0.12  & 0.00  &   & 81.4  & 0.12  & 0.00  &   & 75.5  & 0.11  & 0.00  &   & 62.1  & 0.07  & 0.00 \\
Video-o3  & 57.0  & 0.13  & 0.00  &   & 36.7  & 0.07  & 0.00  &   & 30.2  & 0.07  & 0.00  &   & 36.7  & 0.07  & 0.00 \\
WorldMM  & 1.0  & 0.13  & 0.00  &   & 1.4  & 0.16  & 0.00  &   & 2.5  & 0.23  & 0.00  &   & 0.7  & 0.24  & 0.00 \\
\midrule
\multicolumn{16}{>{\columncolor{grprow}}l}{\textit{Qwen3-VL-8B captions}} \\
Zero-shot  & 1.3  & 0.08  & 0.00  &   & 1.3  & 0.07  & 0.02  &   & 2.4  & 0.08  & 0.03  &   & 1.6  & 0.07  & 0.00 \\
\oursft  & 11.3  & 0.14  & 0.10  &   & 14.9  & 0.15  & 0.19  &   & 12.2  & 0.16  & 0.10  &   & 10.5  & 0.16  & 0.04 \\
\ours  & 0.5  & 0.20  & 0.04  &   & 0.4  & 0.21  & 0.02  &   & 0.6  & 0.20  & 0.01  &   & 1.0  & 0.16  & 0.03 \\
\midrule
\multicolumn{16}{>{\columncolor{grprow}}l}{\textit{Claude Sonnet 5 captions}} \\
Zero-shot  & 1.1  & 0.08  & 0.01  &   & 1.3  & 0.07  & 0.00  &   & 2.6  & 0.08  & 0.04  &   & 1.4  & 0.07  & 0.00 \\
\oursft  & 11.2  & 0.14  & 0.12  &   & 15.4  & 0.15  & 0.09  &   & 12.5  & 0.16  & 0.19  &   & 9.4  & 0.15  & 0.10 \\
\ours  & 0.5  & 0.19  & 0.00  &   & 0.4  & 0.19  & 0.01  &   & 0.8  & 0.21  & 0.04  &   & 0.9  & 0.15  & 0.05 \\
\bottomrule
\end{tabular*}
\end{table*}

\Cref{tab:supp_hw} gives the coefficients of the latency model of \cref{eq:latency}, fitted separately on each GPU with traces of training questions only (69,283 model calls from 6,563 questions on 684 videos for the A100). With videos held out in five-fold cross-validation, the per-turn error of model time is 0.61\% on the A100, 0.77\% on the H100 and 0.90\% on the H200. On the evaluation episodes of \ours, which were never used for fitting, the A100 model predicts the model time of a turn within 2.1\% (median 1.1\%). Over 6,400 whole training episodes on the A100, including tool calls, with the model time predicted with videos held out, the simulated time is within 12\% of the measured time on average (median 9\%), with a net bias of $+0.7$\%. The coefficients follow the hardware specifications: from the A100 to the H200, the prefill coefficient $\beta$ shrinks by a factor of 2.8 against a compute ratio of 3.2, and the decoding coefficient $\kappa$ by 2.2 against a memory bandwidth ratio of 2.4. The constant $\alpha$, dominated by CPU-side work, stays within 25\% across GPUs.

\section{Delay Between the Deadline and the Forced Answer}
\label{sec:supp_delay}

The deadline protocol must not favor any method through the time it takes to obtain the forced answer. \Cref{tab:supp_delay} shows that the delay from the deadline to the end-of-sequence token of the forced answer has a median of at most 0.23 seconds for every method and benchmark, except WorldMM on MLVU with 0.24 seconds over its 181 forced answers. Both are small compared with the shortest budget of 15 seconds. Baseline answers that arrived more than one second after the deadline were rerun, and the few that were late in every attempt are scored wrong. Our models deliver at most 0.2\% of their answers more than one second late, almost all of them when generation was cut at the deadline.

\section{Baseline Details}
\label{sec:supp_baselines}
\textbf{LongVideo-R1}~\cite{ref3} trains a Qwen3-8B~\cite{ref15} reasoner to navigate the authors' Qwen3-VL-32B caption tree and query a Qwen3-VL-32B video-QA tool, which runs on a second A100-80GB GPU. \textbf{VideoSEAL}~\cite{ref4} retrieves clips from a caption index with a fine-tuned 8B planner, filters them with DeepSeek-V3.2~\cite{ref16} and verifies evidence with a visual inspector, for which we use Kimi K2.5~\cite{ref17}. DeepSeek-V3.2 and Kimi K2.5 are served through an API, and their latency counts toward the budget. \textbf{MERIT}~\cite{ref54} is training-free and answers in up to five rounds, each with a search decision, top-10 retrieval over three keys per 30-second clip, one call that filters the retrieved clips with their neighboring captions, and frames of the retrieved clips (six per clip in the first two rounds, one afterwards), followed by a final QA call. All its LLM roles use Qwen3-VL-8B~\cite{ref5}, its index is embedded with Qwen3-Embedding-4B, and its memory text is our Claude Sonnet 5 30-second captions, keyed offline by Qwen3-VL-8B with the prompt of MERIT. \textbf{VTS}~\cite{ref55} uses its released Qwen3-VL-8B checkpoint both as the search policy and as the captioner of child segments, with CLIP ViT-B/32 scene boundaries. It zooms in and out of a temporal tree for at most 15 turns and decodes at most 64 frames per segment at 1\,fps with a short side of 256 pixels at query time. \textbf{Video-o3}~\cite{ref56} uses its released checkpoint, which is built on Qwen2.5-VL-7B because no Qwen3-VL checkpoint is available. It starts from up to 768 frames sampled at 2\,fps and calls its video-crop tool for at most eight turns, and it runs in HF Transformers as released, while all other local models are served with vLLM. \textbf{WorldMM}~\cite{ref32} uses Qwen3-VL-8B for reasoning, retrieval and answering over five rounds of episodic, semantic and visual retrieval, with Qwen3-Embedding-4B and VLM2Vec-V2.0 embeddings. Its memory is built offline without transcripts, from Claude Sonnet 5 10-second captions, with GPT-5.6 Terra for the multi-scale summaries, triples and consolidation. We use the official code and checkpoints of every method and change only the models and memories stated above and the budget elements described in Suppl.~\ref{sec:supp_prompts}. Each local model of these four methods runs on one A100-80GB GPU, one question at a time, and none of them calls an API model while answering. At the deadline, each method receives its own final-answer instruction, and its answer is constrained to the option letters.

\section{Per-Benchmark Results with Standard Deviations}
\label{sec:supp_std}

\Cref{tab:supp_main_std,tab:ablation,tab:supp_transfer_std,tab:supp_sweep_std} give every accuracy of the main paper, except the A100-40GB run of \cref{tab:hw}, as the mean and the sample standard deviation over the three seeds 701, 702 and 703, per benchmark and budget. Every cell uses three complete runs over all questions, and MLVU accuracies are M-avg. \Cref{fig:teaser}b plots the mean over the four benchmarks of the rows of \cref{tab:supp_main_std}, and \cref{fig:ablation} plots the mean over the four benchmarks of each row of \cref{tab:ablation}.

\Cref{tab:ablation} also contains two rows that are not in \cref{fig:ablation}, both with Qwen3-VL-8B captions. Zero-shot Qwen3-VL-8B is the untrained student in our harness, the starting point of \oursft and of GRPO only, with the accuracies of \cref{tab:supp_main_std}. GRPO only runs the GRPO stage of \ours from the zero-shot model, without SFT (Suppl.~\ref{sec:supp_train}). Averaged over the four benchmarks it reaches 55.6, 57.8, 58.3 and 59.5\% at 15, 30, 60 and 120 seconds, against 56.0, 58.7, 61.1 and 62.4\% for \oursft and 58.5, 60.9, 63.4 and 65.5\% for \ours, so starting GRPO from \oursft gives 2.9 to 6.0 points more than starting it from the zero-shot model. It also learns the deadline less well at short budgets, answering only 72\% of the questions in time at 15 seconds, against 98\% for \ours. With Claude Sonnet 5 captions (last row of \cref{tab:ablation}), GRPO only reaches 57.3, 59.9, 61.2 and 61.2\% on average and answers 75.1, 95.1, 99.3 and 100\% of the questions in time at 15, 30, 60 and 120 seconds, 3.4 to 6.5 points below the 60.7, 63.8, 66.1 and 67.7\% of \ours.

\begin{table*}[t]
\centering
\caption{\textbf{Accuracy (\%) of \cref{tab:main}} as mean $\pm$ sample standard deviation over three seeds.}
\label{tab:supp_main_std}
\scriptsize
\setlength{\tabcolsep}{1.2pt}
\begin{tabular*}{\textwidth}{@{\extracolsep{\fill}}l cccc c cccc c cccc c cccc@{}}
\toprule
 & \multicolumn{4}{c}{LVBench} && \multicolumn{4}{c}{Video-MME (long)} && \multicolumn{4}{c}{LongVideoBench (long)} && \multicolumn{4}{c}{MLVU} \\
\cmidrule{2-5} \cmidrule{7-10} \cmidrule{12-15} \cmidrule{17-20}
Budget (s) & 15 & 30 & 60 & 120 && 15 & 30 & 60 & 120 && 15 & 30 & 60 & 120 && 15 & 30 & 60 & 120 \\
\midrule
\midrule
LongVideo-R1 & 46.2{\tiny$\pm$1.4} & 52.2{\tiny$\pm$0.6} & 57.5{\tiny$\pm$1.0} & 58.2{\tiny$\pm$0.5} &  & 53.1{\tiny$\pm$1.0} & 56.5{\tiny$\pm$0.9} & 57.1{\tiny$\pm$1.6} & 57.7{\tiny$\pm$1.6} &  & 40.2{\tiny$\pm$2.0} & 44.6{\tiny$\pm$0.4} & 49.2{\tiny$\pm$1.0} & 52.2{\tiny$\pm$1.2} &  & 61.8{\tiny$\pm$0.2} & 66.5{\tiny$\pm$1.1} & 67.4{\tiny$\pm$1.2} & 69.3{\tiny$\pm$0.3} \\
VideoSEAL & 43.1{\tiny$\pm$0.8} & 52.8{\tiny$\pm$0.6} & 57.2{\tiny$\pm$0.1} & 60.6{\tiny$\pm$0.5} &  & 38.6{\tiny$\pm$2.8} & 47.3{\tiny$\pm$0.9} & 53.3{\tiny$\pm$0.7} & 55.8{\tiny$\pm$1.2} &  & 42.1{\tiny$\pm$0.5} & 48.9{\tiny$\pm$1.5} & 58.0{\tiny$\pm$2.2} & 63.4{\tiny$\pm$0.3} &  & 48.4{\tiny$\pm$0.5} & 62.7{\tiny$\pm$0.2} & 68.8{\tiny$\pm$0.9} & 71.6{\tiny$\pm$0.5} \\
MERIT & 43.9{\tiny$\pm$0.2} & 48.3{\tiny$\pm$0.1} & 49.3{\tiny$\pm$0.6} & 50.4{\tiny$\pm$0.2} &  & 45.1{\tiny$\pm$0.6} & 51.6{\tiny$\pm$0.3} & 50.4{\tiny$\pm$0.7} & 49.9{\tiny$\pm$0.4} &  & 46.7{\tiny$\pm$0.4} & 48.3{\tiny$\pm$1.0} & 50.4{\tiny$\pm$0.7} & 51.1{\tiny$\pm$0.4} &  & 59.0{\tiny$\pm$0.2} & 61.9{\tiny$\pm$0.3} & 62.3{\tiny$\pm$0.1} & 62.1{\tiny$\pm$0.1} \\
VTS & 30.0{\tiny$\pm$0.3} & 35.5{\tiny$\pm$0.7} & 44.0{\tiny$\pm$0.3} & 48.9{\tiny$\pm$0.6} &  & 45.5{\tiny$\pm$0.3} & 49.7{\tiny$\pm$0.4} & 53.2{\tiny$\pm$0.4} & 51.0{\tiny$\pm$1.2} &  & 37.0{\tiny$\pm$0.3} & 46.5{\tiny$\pm$0.5} & 53.4{\tiny$\pm$0.9} & 54.0{\tiny$\pm$1.7} &  & 51.0{\tiny$\pm$0.4} & 60.0{\tiny$\pm$0.2} & 64.5{\tiny$\pm$0.2} & 64.9{\tiny$\pm$0.3} \\
Video-o3 & 28.9{\tiny$\pm$0.0} & 39.3{\tiny$\pm$5.2} & 48.2{\tiny$\pm$0.2} & 47.9{\tiny$\pm$0.1} &  & 41.0{\tiny$\pm$0.0} & 53.1{\tiny$\pm$0.4} & 53.7{\tiny$\pm$0.2} & 54.4{\tiny$\pm$0.2} &  & 40.2{\tiny$\pm$0.0} & 49.2{\tiny$\pm$0.8} & 50.8{\tiny$\pm$0.2} & 49.5{\tiny$\pm$0.2} &  & 61.7{\tiny$\pm$0.3} & 70.9{\tiny$\pm$0.2} & 71.3{\tiny$\pm$0.1} & 70.7{\tiny$\pm$0.1} \\
WorldMM & 44.4{\tiny$\pm$0.6} & 44.9{\tiny$\pm$0.6} & 46.2{\tiny$\pm$0.2} & 46.7{\tiny$\pm$0.7} &  & 46.4{\tiny$\pm$0.2} & 47.0{\tiny$\pm$0.5} & 48.3{\tiny$\pm$0.4} & 48.8{\tiny$\pm$0.8} &  & 52.2{\tiny$\pm$1.0} & 51.7{\tiny$\pm$1.3} & 52.3{\tiny$\pm$0.8} & 51.5{\tiny$\pm$1.1} &  & 56.8{\tiny$\pm$0.4} & 57.1{\tiny$\pm$0.2} & 58.7{\tiny$\pm$0.5} & 58.4{\tiny$\pm$0.3} \\
\midrule
\multicolumn{20}{>{\columncolor{grprow}}l}{\textit{Qwen3-VL-8B captions}} \\
Zero-shot & 41.9{\tiny$\pm$0.6} & 44.3{\tiny$\pm$0.6} & 46.1{\tiny$\pm$0.6} & 46.1{\tiny$\pm$0.6} &  & 45.4{\tiny$\pm$1.2} & 47.4{\tiny$\pm$0.6} & 46.9{\tiny$\pm$1.0} & 48.1{\tiny$\pm$1.6} &  & 46.6{\tiny$\pm$1.6} & 48.1{\tiny$\pm$1.3} & 47.3{\tiny$\pm$1.1} & 50.2{\tiny$\pm$0.9} &  & 58.0{\tiny$\pm$0.5} & 59.3{\tiny$\pm$0.8} & 61.3{\tiny$\pm$0.8} & 61.3{\tiny$\pm$0.3} \\
\oursft & 53.0{\tiny$\pm$0.6} & 57.1{\tiny$\pm$0.5} & 59.0{\tiny$\pm$1.2} & 60.2{\tiny$\pm$0.7} &  & 50.7{\tiny$\pm$1.5} & 53.0{\tiny$\pm$0.4} & 54.7{\tiny$\pm$1.2} & 56.9{\tiny$\pm$0.4} &  & 53.0{\tiny$\pm$1.7} & 56.1{\tiny$\pm$1.9} & 59.6{\tiny$\pm$1.2} & 61.0{\tiny$\pm$0.2} &  & 67.2{\tiny$\pm$0.6} & 68.6{\tiny$\pm$0.2} & 71.3{\tiny$\pm$0.9} & 71.5{\tiny$\pm$0.6} \\
\ours & 56.0{\tiny$\pm$0.6} & 59.4{\tiny$\pm$0.7} & 62.1{\tiny$\pm$0.7} & 63.8{\tiny$\pm$0.2} &  & 51.9{\tiny$\pm$0.9} & 54.1{\tiny$\pm$0.6} & 56.3{\tiny$\pm$1.0} & 58.0{\tiny$\pm$1.1} &  & 55.7{\tiny$\pm$1.3} & 57.3{\tiny$\pm$1.7} & 60.5{\tiny$\pm$1.2} & 64.0{\tiny$\pm$0.4} &  & 70.4{\tiny$\pm$0.5} & 72.6{\tiny$\pm$0.4} & 74.7{\tiny$\pm$0.6} & 76.1{\tiny$\pm$0.7} \\
\midrule
\multicolumn{20}{>{\columncolor{grprow}}l}{\textit{Claude Sonnet 5 captions}} \\
Zero-shot & 45.7{\tiny$\pm$0.5} & 47.5{\tiny$\pm$1.0} & 49.8{\tiny$\pm$0.9} & 49.9{\tiny$\pm$0.4} &  & 45.5{\tiny$\pm$1.2} & 47.7{\tiny$\pm$0.6} & 48.8{\tiny$\pm$0.3} & 48.3{\tiny$\pm$1.6} &  & 48.2{\tiny$\pm$1.5} & 50.5{\tiny$\pm$1.5} & 49.6{\tiny$\pm$0.4} & 50.5{\tiny$\pm$1.0} &  & 61.6{\tiny$\pm$0.3} & 64.0{\tiny$\pm$0.8} & 65.0{\tiny$\pm$0.2} & 65.3{\tiny$\pm$0.4} \\
\oursft & 55.9{\tiny$\pm$1.1} & 59.5{\tiny$\pm$0.5} & 63.5{\tiny$\pm$0.6} & 62.4{\tiny$\pm$0.9} &  & 52.3{\tiny$\pm$0.8} & 53.7{\tiny$\pm$1.4} & 56.1{\tiny$\pm$0.6} & 57.7{\tiny$\pm$1.4} &  & 55.8{\tiny$\pm$1.8} & 58.5{\tiny$\pm$0.8} & 61.2{\tiny$\pm$2.0} & 61.3{\tiny$\pm$1.9} &  & 70.0{\tiny$\pm$0.3} & 72.0{\tiny$\pm$0.8} & 74.0{\tiny$\pm$0.8} & 74.7{\tiny$\pm$0.8} \\
\ours & 58.3{\tiny$\pm$1.0} & 61.9{\tiny$\pm$0.1} & 64.6{\tiny$\pm$1.1} & 65.9{\tiny$\pm$0.4} &  & 54.1{\tiny$\pm$0.9} & 56.5{\tiny$\pm$0.3} & 59.3{\tiny$\pm$1.1} & 59.9{\tiny$\pm$1.2} &  & 58.2{\tiny$\pm$1.5} & 61.2{\tiny$\pm$0.8} & 63.1{\tiny$\pm$0.6} & 66.4{\tiny$\pm$1.8} &  & 72.2{\tiny$\pm$0.4} & 75.5{\tiny$\pm$0.7} & 77.3{\tiny$\pm$0.5} & 78.6{\tiny$\pm$1.2} \\
\bottomrule
\end{tabular*}
\end{table*}

\begin{table*}[t]
\centering
\caption{\textbf{Ablations of the training recipe} (\cref{fig:ablation}), accuracy (\%) with Qwen3-VL-8B captions (last row: Claude Sonnet 5 captions, as noted) as mean $\pm$ sample standard deviation over three seeds; columns are budgets in seconds; best per block in bold, not counting No-budget SFT, which has no deadline. Teacher-clock SFT is trained on trajectories whose remaining times come from the teacher's measured API time instead of the simulated clock. GRPO only applies the GRPO stage of \ours to the zero-shot Qwen3-VL-8B without SFT. Blocks with one row have no bold entry. $^\ddagger$Trained on trajectories without any budget and evaluated without a deadline, up to 50 turns. All runs are described in Suppl.~\ref{sec:supp_train}.}
\label{tab:ablation}
\scriptsize
\setlength{\tabcolsep}{1.0pt}
\begin{tabular*}{\textwidth}{@{\extracolsep{\fill}}l cccc c cccc c cccc c cccc@{}}
\toprule
 & \multicolumn{4}{c}{LVBench} && \multicolumn{4}{c}{Video-MME (long)} && \multicolumn{4}{c}{LongVideoBench (long)} && \multicolumn{4}{c}{MLVU} \\
\cmidrule{2-5} \cmidrule{7-10} \cmidrule{12-15} \cmidrule{17-20}
Training & 15 & 30 & 60 & 120 && 15 & 30 & 60 & 120 && 15 & 30 & 60 & 120 && 15 & 30 & 60 & 120 \\
\midrule
\midrule
\multicolumn{20}{>{\columncolor{grprow}}l}{\textit{No training, Qwen3-VL-8B}} \\
Zero-shot & 41.9{\tiny$\pm$0.6} & 44.3{\tiny$\pm$0.6} & 46.1{\tiny$\pm$0.6} & 46.1{\tiny$\pm$0.6} &  & 45.4{\tiny$\pm$1.2} & 47.4{\tiny$\pm$0.6} & 46.9{\tiny$\pm$1.0} & 48.1{\tiny$\pm$1.6} &  & 46.6{\tiny$\pm$1.6} & 48.1{\tiny$\pm$1.3} & 47.3{\tiny$\pm$1.1} & 50.2{\tiny$\pm$0.9} &  & 58.0{\tiny$\pm$0.5} & 59.3{\tiny$\pm$0.8} & 61.3{\tiny$\pm$0.8} & 61.3{\tiny$\pm$0.3} \\
\midrule
\multicolumn{20}{>{\columncolor{grprow}}l}{\textit{SFT data}} \\
\oursft (ours) & \textbf{53.0}{\tiny$\pm$0.6} & \textbf{57.1}{\tiny$\pm$0.5} & \textbf{59.0}{\tiny$\pm$1.2} & \textbf{60.2}{\tiny$\pm$0.7} &  & \textbf{50.7}{\tiny$\pm$1.5} & 53.0{\tiny$\pm$0.4} & 54.7{\tiny$\pm$1.2} & \textbf{56.9}{\tiny$\pm$0.4} &  & \textbf{53.0}{\tiny$\pm$1.7} & \textbf{56.1}{\tiny$\pm$1.9} & \textbf{59.6}{\tiny$\pm$1.2} & \textbf{61.0}{\tiny$\pm$0.2} &  & \textbf{67.2}{\tiny$\pm$0.6} & 68.6{\tiny$\pm$0.2} & \textbf{71.3}{\tiny$\pm$0.9} & \textbf{71.5}{\tiny$\pm$0.6} \\
Teacher-clock SFT & 47.2{\tiny$\pm$1.4} & 55.4{\tiny$\pm$0.6} & 57.0{\tiny$\pm$0.5} & 57.8{\tiny$\pm$0.5} &  & 48.8{\tiny$\pm$1.2} & \textbf{53.4}{\tiny$\pm$0.7} & \textbf{55.3}{\tiny$\pm$0.5} & 56.3{\tiny$\pm$2.0} &  & 51.0{\tiny$\pm$0.7} & 54.3{\tiny$\pm$0.7} & 56.3{\tiny$\pm$0.3} & 56.3{\tiny$\pm$1.1} &  & 65.4{\tiny$\pm$0.2} & \textbf{69.1}{\tiny$\pm$0.9} & 69.8{\tiny$\pm$0.4} & 70.8{\tiny$\pm$0.7} \\
No-budget SFT$^\ddagger$ & \multicolumn{4}{c}{59.6{\tiny$\pm$0.3}} &  & \multicolumn{4}{c}{55.9{\tiny$\pm$1.0}} &  & \multicolumn{4}{c}{57.4{\tiny$\pm$0.4}} &  & \multicolumn{4}{c}{71.8{\tiny$\pm$0.8}} \\
\midrule
\multicolumn{20}{>{\columncolor{grprow}}l}{\textit{GRPO, initialized from \oursft}} \\
\ours (ours) & \textbf{56.0}{\tiny$\pm$0.6} & \textbf{59.4}{\tiny$\pm$0.7} & \textbf{62.1}{\tiny$\pm$0.7} & \textbf{63.8}{\tiny$\pm$0.2} &  & \textbf{51.9}{\tiny$\pm$0.9} & 54.1{\tiny$\pm$0.6} & 56.3{\tiny$\pm$1.0} & \textbf{58.0}{\tiny$\pm$1.1} &  & \textbf{55.7}{\tiny$\pm$1.3} & 57.3{\tiny$\pm$1.7} & \textbf{60.5}{\tiny$\pm$1.2} & \textbf{64.0}{\tiny$\pm$0.4} &  & \textbf{70.4}{\tiny$\pm$0.5} & \textbf{72.6}{\tiny$\pm$0.4} & \textbf{74.7}{\tiny$\pm$0.6} & \textbf{76.1}{\tiny$\pm$0.7} \\
\quad w/o grounding judge & 52.9{\tiny$\pm$0.9} & 57.7{\tiny$\pm$0.7} & 59.8{\tiny$\pm$0.6} & 61.1{\tiny$\pm$0.7} &  & 51.1{\tiny$\pm$0.8} & \textbf{55.0}{\tiny$\pm$1.5} & \textbf{57.1}{\tiny$\pm$0.5} & \textbf{58.0}{\tiny$\pm$1.1} &  & 53.3{\tiny$\pm$0.9} & 55.1{\tiny$\pm$0.5} & 56.9{\tiny$\pm$0.9} & 58.6{\tiny$\pm$0.6} &  & 67.7{\tiny$\pm$0.7} & 69.9{\tiny$\pm$1.0} & 72.1{\tiny$\pm$0.2} & 72.5{\tiny$\pm$0.8} \\
\quad plain GRPO & 51.9{\tiny$\pm$1.1} & 56.1{\tiny$\pm$1.2} & 56.4{\tiny$\pm$0.6} & 53.2{\tiny$\pm$0.8} &  & 51.5{\tiny$\pm$1.5} & 53.3{\tiny$\pm$0.9} & 54.7{\tiny$\pm$1.7} & 54.9{\tiny$\pm$1.3} &  & 53.3{\tiny$\pm$1.1} & \textbf{57.7}{\tiny$\pm$0.4} & 56.1{\tiny$\pm$1.1} & 53.8{\tiny$\pm$1.5} &  & 67.8{\tiny$\pm$0.3} & 69.5{\tiny$\pm$0.4} & 69.9{\tiny$\pm$0.5} & 68.9{\tiny$\pm$0.6} \\
\midrule
\multicolumn{20}{>{\columncolor{grprow}}l}{\textit{GRPO from the zero-shot model, without SFT}} \\
GRPO only (no SFT) & 54.2{\tiny$\pm$1.1} & 56.1{\tiny$\pm$1.3} & 56.2{\tiny$\pm$0.4} & 57.3{\tiny$\pm$1.0} &  & 48.7{\tiny$\pm$2.0} & 51.0{\tiny$\pm$0.4} & 51.3{\tiny$\pm$1.2} & 51.9{\tiny$\pm$0.9} &  & 53.0{\tiny$\pm$0.6} & 54.4{\tiny$\pm$0.4} & 54.3{\tiny$\pm$0.2} & 57.3{\tiny$\pm$1.9} &  & 66.4{\tiny$\pm$0.3} & 69.8{\tiny$\pm$0.4} & 71.4{\tiny$\pm$0.8} & 71.3{\tiny$\pm$1.5} \\
\quad with Sonnet 5 captions & 57.4{\tiny$\pm$1.4} & 58.7{\tiny$\pm$0.4} & 58.7{\tiny$\pm$1.0} & 59.7{\tiny$\pm$0.2} &  & 50.3{\tiny$\pm$0.4} & 52.4{\tiny$\pm$0.8} & 54.8{\tiny$\pm$2.0} & 53.4{\tiny$\pm$0.3} &  & 52.2{\tiny$\pm$1.0} & 56.4{\tiny$\pm$0.7} & 57.9{\tiny$\pm$0.7} & 58.3{\tiny$\pm$1.5} &  & 69.2{\tiny$\pm$0.6} & 72.2{\tiny$\pm$0.4} & 73.2{\tiny$\pm$0.3} & 73.3{\tiny$\pm$0.3} \\
\bottomrule
\end{tabular*}
\end{table*}

\begin{table*}[t]
\centering
\caption{\textbf{Accuracy (\%) of \cref{tab:transfer,tab:hw}}, \ours with caption memories and GPUs not used in training, as mean $\pm$ sample standard deviation over three seeds. Caption memories are evaluated on the A100-80GB. The A100-40GB run of \cref{tab:hw} is LVBench only and not repeated here.}
\label{tab:supp_transfer_std}
\scriptsize
\setlength{\tabcolsep}{0.6pt}
\begin{tabular*}{\textwidth}{@{\extracolsep{\fill}}l cccc c cccc c cccc c cccc@{}}
\toprule
 & \multicolumn{4}{c}{LVBench} && \multicolumn{4}{c}{Video-MME (long)} && \multicolumn{4}{c}{LongVideoBench (long)} && \multicolumn{4}{c}{MLVU} \\
\cmidrule{2-5} \cmidrule{7-10} \cmidrule{12-15} \cmidrule{17-20}
Budget (s) & 15 & 30 & 60 & 120 && 15 & 30 & 60 & 120 && 15 & 30 & 60 & 120 && 15 & 30 & 60 & 120 \\
\midrule
\midrule
\multicolumn{20}{>{\columncolor{grprow}}l}{\textit{Caption memory (A100-80GB)}} \\
Qwen3-VL-8B (training) & 56.0{\tiny$\pm$0.6} & 59.4{\tiny$\pm$0.7} & 62.1{\tiny$\pm$0.7} & 63.8{\tiny$\pm$0.2} &  & 51.9{\tiny$\pm$0.9} & 54.1{\tiny$\pm$0.6} & 56.3{\tiny$\pm$1.0} & 58.0{\tiny$\pm$1.1} &  & 55.7{\tiny$\pm$1.3} & 57.3{\tiny$\pm$1.7} & 60.5{\tiny$\pm$1.2} & 64.0{\tiny$\pm$0.4} &  & 70.4{\tiny$\pm$0.5} & 72.6{\tiny$\pm$0.4} & 74.7{\tiny$\pm$0.6} & 76.1{\tiny$\pm$0.7} \\
Qwen3.5-27B & 59.1{\tiny$\pm$1.2} & 61.0{\tiny$\pm$1.2} & 63.5{\tiny$\pm$0.5} & 65.1{\tiny$\pm$0.8} &  & 53.7{\tiny$\pm$0.7} & 56.2{\tiny$\pm$0.8} & 57.6{\tiny$\pm$0.8} & 60.8{\tiny$\pm$0.8} &  & 56.9{\tiny$\pm$0.4} & 61.3{\tiny$\pm$1.5} & 62.7{\tiny$\pm$1.3} & 66.0{\tiny$\pm$1.5} &  & 72.0{\tiny$\pm$0.7} & 75.5{\tiny$\pm$0.8} & 76.8{\tiny$\pm$0.7} & 78.3{\tiny$\pm$0.1} \\
GPT-6.1 Sol & 58.1{\tiny$\pm$0.4} & 61.0{\tiny$\pm$1.0} & 63.8{\tiny$\pm$0.4} & 65.7{\tiny$\pm$0.8} &  & 51.9{\tiny$\pm$0.3} & 55.5{\tiny$\pm$0.9} & 58.2{\tiny$\pm$1.8} & 58.6{\tiny$\pm$0.2} &  & 59.0{\tiny$\pm$0.7} & 60.0{\tiny$\pm$1.0} & 64.2{\tiny$\pm$2.1} & 66.3{\tiny$\pm$1.0} &  & 72.7{\tiny$\pm$0.7} & 76.1{\tiny$\pm$0.5} & 78.2{\tiny$\pm$0.2} & 78.9{\tiny$\pm$0.3} \\
Claude Sonnet 5 & 58.3{\tiny$\pm$1.0} & 61.9{\tiny$\pm$0.1} & 64.6{\tiny$\pm$1.1} & 65.9{\tiny$\pm$0.4} &  & 54.1{\tiny$\pm$0.9} & 56.5{\tiny$\pm$0.3} & 59.3{\tiny$\pm$1.1} & 59.9{\tiny$\pm$1.2} &  & 58.2{\tiny$\pm$1.5} & 61.2{\tiny$\pm$0.8} & 63.1{\tiny$\pm$0.6} & 66.4{\tiny$\pm$1.8} &  & 72.2{\tiny$\pm$0.4} & 75.5{\tiny$\pm$0.7} & 77.3{\tiny$\pm$0.5} & 78.6{\tiny$\pm$1.2} \\
\midrule
\multicolumn{20}{>{\columncolor{grprow}}l}{\textit{Real H100 GPU}} \\
Qwen3-VL-8B memory & 57.7{\tiny$\pm$1.1} & 61.4{\tiny$\pm$0.4} & 62.8{\tiny$\pm$1.0} & 63.7{\tiny$\pm$0.5} &  & 53.5{\tiny$\pm$0.2} & 55.3{\tiny$\pm$0.6} & 56.7{\tiny$\pm$1.2} & 59.8{\tiny$\pm$1.1} &  & 55.8{\tiny$\pm$0.9} & 59.8{\tiny$\pm$1.4} & 61.9{\tiny$\pm$0.5} & 62.3{\tiny$\pm$1.7} &  & 70.9{\tiny$\pm$0.5} & 73.6{\tiny$\pm$0.7} & 75.8{\tiny$\pm$0.1} & 76.6{\tiny$\pm$0.5} \\
Claude Sonnet 5 memory & 60.5{\tiny$\pm$0.3} & 62.9{\tiny$\pm$0.3} & 64.3{\tiny$\pm$0.7} & 66.8{\tiny$\pm$0.3} &  & 54.8{\tiny$\pm$1.7} & 57.2{\tiny$\pm$1.1} & 57.6{\tiny$\pm$1.1} & 60.0{\tiny$\pm$0.5} &  & 57.9{\tiny$\pm$1.0} & 62.3{\tiny$\pm$1.6} & 63.5{\tiny$\pm$0.5} & 65.0{\tiny$\pm$1.6} &  & 73.9{\tiny$\pm$0.5} & 75.5{\tiny$\pm$0.2} & 77.8{\tiny$\pm$0.7} & 78.4{\tiny$\pm$0.4} \\
\midrule
\multicolumn{20}{>{\columncolor{grprow}}l}{\textit{Real H200 GPU}} \\
Qwen3-VL-8B memory & 57.8{\tiny$\pm$1.1} & 61.2{\tiny$\pm$0.5} & 62.4{\tiny$\pm$0.6} & 63.5{\tiny$\pm$0.8} &  & 54.9{\tiny$\pm$0.7} & 55.5{\tiny$\pm$0.4} & 57.9{\tiny$\pm$1.4} & 58.1{\tiny$\pm$1.6} &  & 57.9{\tiny$\pm$1.0} & 59.3{\tiny$\pm$0.8} & 62.2{\tiny$\pm$1.0} & 64.0{\tiny$\pm$0.6} &  & 71.4{\tiny$\pm$0.3} & 74.0{\tiny$\pm$0.3} & 76.0{\tiny$\pm$0.4} & 76.8{\tiny$\pm$0.8} \\
Claude Sonnet 5 memory & 60.6{\tiny$\pm$0.9} & 63.6{\tiny$\pm$0.4} & 64.6{\tiny$\pm$0.5} & 65.9{\tiny$\pm$0.1} &  & 56.0{\tiny$\pm$1.2} & 57.0{\tiny$\pm$0.2} & 58.0{\tiny$\pm$0.8} & 59.8{\tiny$\pm$0.4} &  & 60.6{\tiny$\pm$0.6} & 63.1{\tiny$\pm$2.0} & 64.2{\tiny$\pm$0.6} & 66.4{\tiny$\pm$0.9} &  & 73.9{\tiny$\pm$0.4} & 76.5{\tiny$\pm$0.8} & 77.9{\tiny$\pm$0.2} & 78.5{\tiny$\pm$0.4} \\
\bottomrule
\end{tabular*}
\end{table*}

\section{Budget Usage}
\label{sec:supp_usage}

\begin{table*}[t]
  \begin{minipage}[t]{0.485\textwidth}
    \vspace{0pt}\centering
    % body of tables/supp_median_time.tex without the float, for side-by-side placement in X_suppl.tex
  \centering
  \caption{\textbf{Median time used} per question (s) and accuracy at 120 seconds (\%), over the four benchmarks and three seeds (our models: Qwen3-VL-8B captions; baselines: their own pipelines). $\Delta$: median time at 120 seconds minus that at 60 seconds, computed before rounding. Small numbers give the 10th and 90th percentiles of the time used. In the $\Delta$ and accuracy columns, the largest value is in bold and the second largest underlined.}
  \label{tab:median_time}
  \scriptsize
  \setlength{\tabcolsep}{1.5pt}
  \renewcommand{\arraystretch}{0.95}
  \begin{tabular*}{\linewidth}{@{\extracolsep{\fill}}l ccccc c@{}}
  \toprule
   & \multicolumn{4}{c}{Budget (s)} & & Acc. \\
  \cmidrule{2-5}
  Method & 15 & 30 & 60 & 120 & $\Delta$ & 120\,s \\
  \midrule
  \midrule
\textbf{\ours (ours)} & 9.1{\tiny\,6--12} & 16.8{\tiny\,9--23} & 21.6{\tiny\,13--46} & 42.7{\tiny\,30--79} & \second{+21.1} & \best{65.5} \\
LongVideo-R1 & 15.0{\tiny\,10--15} & 24.9{\tiny\,14--30} & 34.1{\tiny\,17--59} & 38.3{\tiny\,19--76} & +4.2 & 59.4 \\
VideoSEAL & 15.0{\tiny\,14--15} & 25.9{\tiny\,14--30} & 35.0{\tiny\,16--60} & 43.9{\tiny\,17--103} & +8.9 & \second{62.8} \\
MERIT & 15.0{\tiny\,13--15} & 17.6{\tiny\,13--28} & 20.8{\tiny\,14--49} & 22.0{\tiny\,14--61} & +1.2 & 53.4 \\
VTS & 15.0{\tiny\,15--15} & 30.0{\tiny\,30--30} & 60.0{\tiny\,33--60} & 91.4{\tiny\,33--120} & \best{+31.4} & 54.7 \\
Video-o3 & 15.0{\tiny\,15--15} & 30.0{\tiny\,24--30} & 31.3{\tiny\,24--60} & 31.6{\tiny\,24--61} & +0.2 & 55.6 \\
WorldMM & 6.3{\tiny\,2--10} & 6.5{\tiny\,2--13} & 7.2{\tiny\,3--20} & 7.5{\tiny\,3--22} & +0.3 & 51.4 \\
Zero-shot & 3.8{\tiny\,3--8} & 4.1{\tiny\,3--10} & 4.3{\tiny\,3--12} & 5.1{\tiny\,3--15} & +0.9 & 51.4 \\
  \bottomrule
  \end{tabular*}

  \end{minipage}\hfill
  \begin{minipage}[t]{0.485\textwidth}
    \vspace{0pt}\centering
    \captionsetup{type=figure}
    \setcounter{figure}{3}% numbered S4: Fig. S3 (output tokens) is printed earlier
    \includegraphics[width=\linewidth]{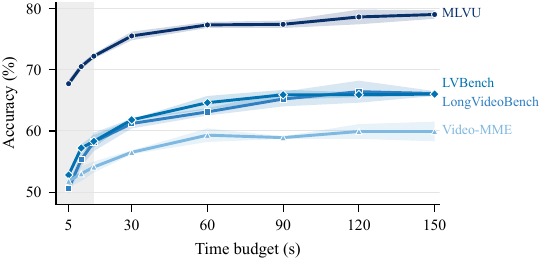}
    \caption{\textbf{Accuracy of \ours at budgets from 5 to 150 seconds} per benchmark (Claude Sonnet 5 captions). Lines show the mean over three seeds, and bands span $\pm$ one sample standard deviation. Video-MME and LongVideoBench use their long splits. The gray region marks the budgets of 5 and 10 seconds, which are shorter than any training budget (SFT: 15 to 149 seconds, GRPO: 15 to 150 seconds) and than the shortest budget of the main evaluation.}
    \label{fig:sweep}
  \end{minipage}
\end{table*}

\Cref{tab:median_time} gives the median time per question behind \cref{fig:usage}b and the accuracy at 120 seconds. From 60 to 120 seconds ($\Delta$), the median time of \ours grows by 21.1 seconds, against 0.2 to 8.9 seconds (3.0 on average) for the baselines other than VTS. VTS grows by 31.4 seconds because it runs into the deadline, but reaches 54.7\% at 120 seconds, against 65.5\% for \ours. Using less than half of a 120-second budget does not leave accuracy unused. With Claude Sonnet 5 captions, \oursft and GRPO without the judge answer after 100.1 and 106.3 seconds on average, more than twice as late as \ours (48.8 seconds), and are 3.7 and 3.4 points less accurate (\cref{tab:supp_longer_budget}). \ours stops once its evidence suffices, and its answers given within the first quarter of a 60- or 120-second budget are 78 to 93\% correct (Suppl.~\ref{sec:supp_grpo_behavior}).

\begin{table*}[t]
\centering
\caption{\textbf{Budget usage per benchmark}, pooled over three seeds (our models: Qwen3-VL-8B captions; baselines: their own pipelines). In time is the share of questions answered before the deadline, Forced the share answered through the forced answer (at the deadline, or at the 50-turn cap of our harness), and the small remainder has no valid answer. Time is the mean time used per question in seconds, capped at the budget, and Turns the mean number of policy (planner) model calls per question in each method's own pipeline, counting calls that finished before the answer.}
\label{tab:supp_usage}
\scriptsize
\setlength{\tabcolsep}{1.2pt}
\begin{tabular*}{\textwidth}{@{\extracolsep{\fill}}l cccc c cccc c cccc c cccc@{}}
\toprule
 & \multicolumn{4}{c}{In time (\%)} && \multicolumn{4}{c}{Forced (\%)} && \multicolumn{4}{c}{Time (s)} && \multicolumn{4}{c}{Turns} \\
\cmidrule{2-5} \cmidrule{7-10} \cmidrule{12-15} \cmidrule{17-20}
Budget (s) & 15 & 30 & 60 & 120 && 15 & 30 & 60 & 120 && 15 & 30 & 60 & 120 && 15 & 30 & 60 & 120 \\
\midrule
\midrule
\multicolumn{20}{>{\columncolor{grprow}}l}{\textit{LVBench}} \\
LongVideo-R1 & 27 & 64 & 93 & 99 &  & 73 & 36 & 7.3 & 0.5 &  & 14.1 & 24.3 & 35.7 & 43.3 &  & 2.9 & 4.1 & 5.5 & 6.4 \\
VideoSEAL & 18 & 62 & 86 & 95 &  & 82 & 38 & 14 & 4.9 &  & 14.6 & 23.2 & 34.6 & 45.5 &  & 1.7 & 2.1 & 2.7 & 3.2 \\
MERIT & 33 & 94 & 98 & 100 &  & 67 & 5.6 & 2.0 & 0 &  & 14.6 & 19.2 & 27.7 & 32.9 &  & 1.9 & 2.1 & 2.7 & 2.9 \\
VTS & 0 & 0.7 & 6.9 & 50 &  & 100 & 99 & 93 & 50 &  & 15.0 & 30.0 & 59.1 & 103.2 &  & 0.1 & 0.5 & 1.8 & 4.6 \\
Video-o3 & 0 & 0.0 & 74 & 98 &  & 100 & 100 & 26 & 2.3 &  & 15.0 & 30.0 & 56.4 & 59.2 &  & 0.0 & 0.6 & 1.9 & 2.0 \\
WorldMM & 97 & 99 & 100 & 100 &  & 2.9 & 0.6 & 0.2 & 0.1 &  & 6.6 & 7.3 & 9.6 & 10.5 &  & 2.1 & 2.3 & 2.7 & 2.8 \\
Zero-shot & 97 & 99 & 99 & 99 &  & 2.9 & 0.9 & 0.6 & 0.7 &  & 5.1 & 6.0 & 7.3 & 8.9 &  & 2.3 & 2.5 & 2.7 & 3.0 \\
\oursft & 92 & 92 & 91 & 79 &  & 7.7 & 8.4 & 9.1 & 21 &  & 7.2 & 13.4 & 36.9 & 99.0 &  & 6.9 & 8.7 & 11.4 & 16.1 \\
\ours & 99 & 100 & 100 & 100 &  & 1.4 & 0.3 & 0.1 & 0 &  & 9.2 & 16.3 & 25.0 & 47.9 &  & 7.0 & 8.5 & 10.6 & 13.5 \\
\midrule
\multicolumn{20}{>{\columncolor{grprow}}l}{\textit{Video-MME (long)}} \\
LongVideo-R1 & 42 & 76 & 96 & 100 &  & 58 & 24 & 3.5 & 0.3 &  & 13.6 & 22.1 & 31.7 & 38.8 &  & 3.4 & 4.6 & 6.1 & 7.2 \\
VideoSEAL & 6.3 & 59 & 81 & 93 &  & 94 & 41 & 19 & 7.2 &  & 14.9 & 25.0 & 38.2 & 53.3 &  & 1.4 & 2.0 & 2.5 & 3.1 \\
MERIT & 33 & 91 & 95 & 100 &  & 67 & 9.4 & 4.5 & 0.0 &  & 14.7 & 20.6 & 32.9 & 41.0 &  & 1.9 & 2.2 & 3.0 & 3.3 \\
VTS & 0 & 1.0 & 10 & 63 &  & 100 & 99 & 90 & 37 &  & 15.0 & 30.0 & 58.6 & 97.6 &  & 0.0 & 0.6 & 2.0 & 5.2 \\
Video-o3 & 0.8 & 59 & 94 & 99 &  & 99 & 41 & 5.5 & 0.6 &  & 15.0 & 27.7 & 30.8 & 32.1 &  & 0.1 & 1.8 & 2.1 & 2.1 \\
WorldMM & 95 & 99 & 100 & 100 &  & 4.9 & 0.6 & 0.0 & 0 &  & 6.2 & 7.8 & 11.5 & 12.8 &  & 2.5 & 2.9 & 3.6 & 3.8 \\
Zero-shot & 97 & 99 & 99 & 99 &  & 2.7 & 1.1 & 0.6 & 0.9 &  & 4.4 & 5.7 & 6.7 & 9.0 &  & 2.1 & 2.4 & 2.7 & 3.1 \\
\oursft & 90 & 90 & 86 & 73 &  & 9.6 & 9.7 & 14 & 27 &  & 7.3 & 14.1 & 41.5 & 105.5 &  & 7.5 & 10.1 & 13.4 & 17.0 \\
\ours & 99 & 100 & 100 & 100 &  & 0.7 & 0.3 & 0.2 & 0.1 &  & 9.1 & 17.5 & 29.2 & 56.0 &  & 8.4 & 10.4 & 13.5 & 16.9 \\
\midrule
\multicolumn{20}{>{\columncolor{grprow}}l}{\textit{LongVideoBench (long)}} \\
LongVideo-R1 & 21 & 59 & 90 & 99 &  & 79 & 41 & 10 & 0.6 &  & 14.5 & 25.7 & 40.0 & 51.3 &  & 2.6 & 3.9 & 5.6 & 7.1 \\
VideoSEAL & 12 & 45 & 72 & 89 &  & 88 & 55 & 28 & 11 &  & 14.7 & 25.4 & 42.1 & 61.0 &  & 1.8 & 2.2 & 3.0 & 4.0 \\
MERIT & 41 & 92 & 96 & 100 &  & 59 & 8.0 & 3.7 & 0 &  & 14.8 & 19.8 & 31.9 & 38.7 &  & 1.9 & 2.1 & 3.0 & 3.4 \\
VTS & 0 & 1.1 & 15 & 82 &  & 100 & 99 & 85 & 18 &  & 15.0 & 29.9 & 58.0 & 87.6 &  & 0.0 & 0.7 & 2.4 & 5.6 \\
Video-o3 & 0 & 80 & 99 & 100 &  & 100 & 20 & 0.8 & 0.2 &  & 15.0 & 28.1 & 29.9 & 30.7 &  & 0.0 & 2.0 & 2.1 & 2.1 \\
WorldMM & 91 & 99 & 100 & 100 &  & 9.4 & 0.5 & 0 & 0 &  & 7.5 & 8.5 & 9.9 & 10.8 &  & 2.3 & 2.3 & 2.6 & 2.7 \\
Zero-shot & 94 & 98 & 99 & 99 &  & 5.9 & 1.7 & 0.9 & 1.1 &  & 6.1 & 7.5 & 9.2 & 11.1 &  & 2.5 & 2.8 & 3.1 & 3.4 \\
\oursft & 92 & 93 & 89 & 77 &  & 8.3 & 6.9 & 11 & 23 &  & 7.4 & 14.1 & 39.0 & 98.2 &  & 6.8 & 8.4 & 11.7 & 16.1 \\
\ours & 98 & 100 & 100 & 100 &  & 2.0 & 0.4 & 0 & 0.1 &  & 9.8 & 17.2 & 27.2 & 49.6 &  & 7.1 & 9.0 & 11.8 & 14.4 \\
\midrule
\multicolumn{20}{>{\columncolor{grprow}}l}{\textit{MLVU}} \\
LongVideo-R1 & 37 & 73 & 88 & 96 &  & 63 & 27 & 12 & 3.6 &  & 13.6 & 22.8 & 35.5 & 44.0 &  & 3.4 & 4.7 & 6.1 & 7.2 \\
VideoSEAL & 15 & 61 & 82 & 93 &  & 85 & 39 & 18 & 7.4 &  & 14.6 & 23.7 & 35.8 & 52.3 &  & 1.5 & 2.0 & 2.5 & 3.0 \\
MERIT & 49 & 99 & 100 & 100 &  & 51 & 0.7 & 0.1 & 0 &  & 14.1 & 17.4 & 20.7 & 21.9 &  & 1.9 & 2.1 & 2.6 & 2.9 \\
VTS & 0.5 & 20 & 50 & 81 &  & 100 & 80 & 50 & 19 &  & 15.0 & 28.6 & 48.1 & 67.4 &  & 0.1 & 1.1 & 2.6 & 4.0 \\
Video-o3 & 1.4 & 58 & 94 & 99 &  & 99 & 42 & 6.0 & 0.4 &  & 15.0 & 27.0 & 31.5 & 32.7 &  & 0.6 & 1.8 & 2.3 & 2.4 \\
WorldMM & 98 & 99 & 100 & 100 &  & 2.3 & 0.5 & 0.0 & 0 &  & 6.1 & 6.8 & 8.9 & 9.5 &  & 2.2 & 2.4 & 2.9 & 3.0 \\
Zero-shot & 96 & 99 & 99 & 100 &  & 3.9 & 1.4 & 0.7 & 0.5 &  & 4.4 & 5.5 & 6.3 & 7.7 &  & 2.2 & 2.4 & 2.6 & 2.8 \\
\oursft & 92 & 94 & 92 & 80 &  & 7.9 & 6.5 & 8.0 & 19 &  & 6.3 & 12.3 & 36.1 & 98.6 &  & 6.9 & 8.4 & 11.0 & 16.4 \\
\ours & 97 & 99 & 100 & 100 &  & 2.6 & 0.7 & 0.3 & 0.1 &  & 8.8 & 15.7 & 24.0 & 46.8 &  & 7.1 & 8.6 & 10.5 & 13.4 \\
\bottomrule
\end{tabular*}
\end{table*}

\Cref{tab:supp_usage} gives the budget usage of \cref{sec:usage} on all four benchmarks. Our models use Qwen3-VL-8B captions. The pattern of \cref{fig:usage} holds on every benchmark: at 15 seconds, VTS and Video-o3 answer at most 1.4\% of the questions before the deadline, while \ours answers at least 97\% in time at every budget and spends 46.8 to 56.0 seconds per question at 120 seconds, less than half of the budget.

\section{Where the Time Goes}
\label{sec:supp_time_breakdown}

\begin{table*}[t]
  \begin{minipage}[t]{0.485\textwidth}
    \vspace{0pt}\centering
    % body of tables/supp_time_breakdown.tex without the float, for side-by-side placement in X_suppl.tex
% generated by figures/scripts/time_breakdown.py
\centering
\caption{\textbf{Where \ours spends its time} (Claude Sonnet 5 captions, A100-80GB), mean seconds per question and share of the total, over the four benchmarks and three seeds. Text generation and tool times are measured; the rest of each LLM call is split between text and image tokens with the prefill terms of the latency model (\cref{tab:supp_hw}). Other covers opening the video, the harness and forced answers. Image tokens is the mean number of image tokens per question.}
\label{tab:supp_time_breakdown}
\footnotesize
\setlength{\tabcolsep}{2.5pt}
\begin{tabular*}{\linewidth}{@{\extracolsep{\fill}}lcccc@{}}
\toprule
 & \multicolumn{4}{c}{Budget (s)} \\
\cmidrule(l){2-5}
Activity & 15 & 30 & 60 & 120 \\
\midrule
\midrule
Text prefill & 0.8 (9\%) & 1.2 (7\%) & 1.8 (7\%) & 2.6 (5\%) \\
Image prefill & 1.0 (11\%) & 2.4 (15\%) & 3.8 (15\%) & 6.0 (12\%) \\
Text generation & 5.1 (56\%) & 9.3 (57\%) & 15.0 (59\%) & 33.6 (69\%) \\
Caption search & 0.8 (8\%) & 0.9 (5\%) & 1.1 (4\%) & 1.3 (3\%) \\
Frame retrieval & 0.9 (10\%) & 2.2 (13\%) & 3.3 (13\%) & 4.7 (10\%) \\
Other & 0.5 (5\%) & 0.5 (3\%) & 0.4 (2\%) & 0.5 (1\%) \\
\midrule
Total time (s) & 9.1 & 16.3 & 25.4 & 48.8 \\
Image tokens & 5,803 & 12,992 & 19,045 & 27,523 \\
\bottomrule
\end{tabular*}

  \end{minipage}\hfill
  \begin{minipage}[t]{0.485\textwidth}
    \vspace{0pt}\centering
    % body of tables/supp_category.tex without the float, for side-by-side placement in X_suppl.tex
  \centering
  \caption{\textbf{Accuracy of \ours per question type} (\%, Claude Sonnet 5 captions, mean over three seeds) at 15 and 120 seconds. Types with at least 50 questions; LongVideoBench is grouped by its two levels. $n$ is the number of questions of a type (an LVBench question can have several types), and Gain is the accuracy at 120 seconds minus that at 15 seconds, computed before rounding; rows are sorted by the gain within each benchmark.}
  \label{tab:supp_category}
  \scriptsize
  \setlength{\tabcolsep}{3pt}
  \begin{tabular*}{\linewidth}{@{\extracolsep{\fill}}l r ccc@{}}
  \toprule
  Question type & $n$ & 15\,s & 120\,s & Gain \\
  \midrule
  \midrule
  \multicolumn{5}{>{\columncolor{grprow}}l}{\textit{LVBench}} \\
  Event understanding & 647 & 55.2 & 63.8 & +8.7 \\
  Entity recognition & 677 & 59.3 & 67.5 & +8.1 \\
  Summarization & 58 & 39.1 & 46.6 & +7.5 \\
  Key information retrieval & 291 & 69.5 & 75.7 & +6.2 \\
  Temporal grounding & 220 & 62.4 & 67.9 & +5.5 \\
  Reasoning & 201 & 49.6 & 54.1 & +4.5 \\
  \midrule
  \multicolumn{5}{>{\columncolor{grprow}}l}{\textit{Video-MME (long)}} \\
  Information synopsis & 163 & 66.3 & 76.5 & +10.2 \\
  Temporal reasoning & 91 & 55.3 & 63.0 & +7.7 \\
  Object reasoning & 240 & 49.9 & 56.8 & +6.9 \\
  Object recognition & 54 & 54.9 & 59.9 & +4.9 \\
  Action reasoning & 180 & 51.1 & 55.0 & +3.9 \\
  Action recognition & 63 & 55.0 & 57.7 & +2.6 \\
  \midrule
  \multicolumn{5}{>{\columncolor{grprow}}l}{\textit{LongVideoBench (long)}} \\
  Relation (L2) & 330 & 50.7 & 60.0 & +9.3 \\
  Perception (L1) & 234 & 68.7 & 75.5 & +6.8 \\
  \midrule
  \multicolumn{5}{>{\columncolor{grprow}}l}{\textit{MLVU}} \\
  Order & 259 & 66.9 & 87.1 & +20.2 \\
  Count & 206 & 56.8 & 63.9 & +7.1 \\
  Ego & 352 & 69.8 & 74.8 & +5.0 \\
  Plot QA & 539 & 80.7 & 85.7 & +4.9 \\
  Topic reasoning & 263 & 82.3 & 85.6 & +3.3 \\
  Anomaly recognition & 200 & 66.3 & 69.2 & +2.8 \\
  Needle QA & 355 & 82.8 & 83.8 & +0.9 \\
  \bottomrule
  \end{tabular*}

  \end{minipage}
\end{table*}

\Cref{tab:supp_time_breakdown} splits the time \ours spends per question into prefill, text generation and tool calls. At 15 seconds, \ours takes 9.1 seconds per question on average, of which text generation takes 5.1 seconds (56\%), prefill 1.8 seconds and the two tools 1.7 seconds. Text generation grows fastest with the budget, to 33.6 seconds or 69\% of the total at 120 seconds, because the agent writes more reasoning per question (442 to 2,650 output tokens) over a longer context. Visual checks grow with it: frame retrieval and the prefill of its 266 tokens per frame rise from 1.9 seconds at 15 seconds to 10.8 seconds at 120 seconds, about a fifth of the total, as the agent views 23 to 106 frames (5,803 to 27,523 image tokens) per question. Caption search stays cheap at 0.8 to 1.3 seconds, text prefill stays below 3 seconds, and other costs stay near 0.5 seconds, so a longer budget goes mainly into reasoning and visual checks.

\setcounter{figure}{2}% Fig. S3; Fig. S4 (budget sweep) is defined earlier in the source
\begin{figure}[t]
  \centering
  \includegraphics[width=\linewidth]{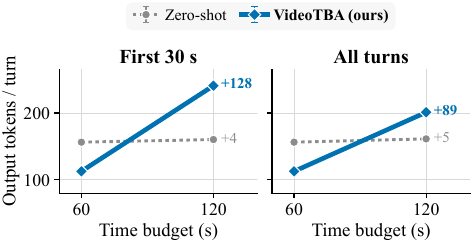}
  \caption{\textbf{Output tokens per turn of zero-shot Qwen3-VL-8B and \ours at 60 and 120 seconds} (Claude Sonnet 5 captions), for the same question and seed at both budgets, pooled over the four benchmarks and three seeds. Left, turns that start in the first 30 seconds; right, all turns. Labels give the difference between 120 and 60 seconds, and error bars show 95\% bootstrap intervals over questions.}
  \label{fig:supp_outtok}
\end{figure}
\setcounter{figure}{4}

The extra reasoning starts with the first turn. \Cref{fig:supp_outtok} compares the length of each reply for the same question and seed at 60 and 120 seconds. Zero-shot writes about 160 tokens per turn at both budgets, while \ours writes 113 tokens per turn in the first 30 seconds at 60 seconds and 241 at 120 seconds, and 113 against 201 tokens over all turns, so it adapts how long it thinks to the budget from the start of the episode.

\section{Gains per Question Type}
\label{sec:supp_category}

\Cref{tab:supp_category} splits the accuracy of \ours at 15 and 120 seconds by the question types of each benchmark. The longer budget improves every one of the 21 types with at least 50 questions, by 0.9 to 20.2 points. The largest gains come from questions that require locating and comparing several moments of the video, such as ordering events in MLVU (+20.2), relation questions in LongVideoBench (+9.3 against +6.8 for perception) and information synopsis in Video-MME (+10.2). The smallest gains are for needle QA (+0.9), anomaly recognition (+2.8) and topic reasoning (+3.3) in MLVU and action recognition (+2.6) in Video-MME. Needle QA and topic reasoning are already above 82\% at 15 seconds.

\section{Evaluation on Out-of-Domain Time Budgets}
\label{sec:supp_sweep}

\begin{table*}[t]
\centering
\caption{\textbf{Accuracy (\%) of \ours at budgets from 5 to 150 seconds}, mean $\pm$ sample standard deviation over three seeds. Video-MME and LongVideoBench use their long splits. Forced answers make up 12.7 to 33.1\% of the answers at 5 seconds and 2.0 to 7.0\% at 10 seconds, over benchmarks and caption memories.}
\label{tab:supp_sweep_std}
\scriptsize
\setlength{\tabcolsep}{2pt}
\begin{tabular*}{\textwidth}{@{\extracolsep{\fill}}l cccccccc@{}}
\toprule
Budget (s) & 5 & 10 & 15 & 30 & 60 & 90 & 120 & 150 \\
\midrule
\midrule
\multicolumn{9}{>{\columncolor{grprow}}l}{\textit{Claude Sonnet 5 captions}} \\
LVBench & 52.8{\tiny$\pm$0.5} & 57.2{\tiny$\pm$0.6} & 58.3{\tiny$\pm$1.0} & 61.9{\tiny$\pm$0.1} & 64.6{\tiny$\pm$1.1} & 65.9{\tiny$\pm$0.8} & 65.9{\tiny$\pm$0.4} & 66.0{\tiny$\pm$0.3} \\
Video-MME & 51.8{\tiny$\pm$1.0} & 53.0{\tiny$\pm$1.2} & 54.1{\tiny$\pm$0.9} & 56.5{\tiny$\pm$0.3} & 59.3{\tiny$\pm$1.1} & 58.9{\tiny$\pm$0.2} & 59.9{\tiny$\pm$1.2} & 59.9{\tiny$\pm$1.6} \\
LongVideoBench & 50.6{\tiny$\pm$0.9} & 55.3{\tiny$\pm$1.1} & 58.2{\tiny$\pm$1.5} & 61.2{\tiny$\pm$0.8} & 63.1{\tiny$\pm$0.6} & 65.2{\tiny$\pm$1.2} & 66.4{\tiny$\pm$1.8} & 66.1{\tiny$\pm$0.4} \\
MLVU & 67.7{\tiny$\pm$0.6} & 70.5{\tiny$\pm$0.5} & 72.2{\tiny$\pm$0.4} & 75.5{\tiny$\pm$0.7} & 77.3{\tiny$\pm$0.5} & 77.4{\tiny$\pm$0.6} & 78.6{\tiny$\pm$1.2} & 79.0{\tiny$\pm$0.7} \\
\midrule
\multicolumn{9}{>{\columncolor{grprow}}l}{\textit{Qwen3-VL-8B captions}} \\
LVBench & 50.6{\tiny$\pm$0.6} & 54.4{\tiny$\pm$0.2} & 56.0{\tiny$\pm$0.6} & 59.4{\tiny$\pm$0.7} & 62.1{\tiny$\pm$0.7} & 62.6{\tiny$\pm$0.5} & 63.8{\tiny$\pm$0.2} & 63.6{\tiny$\pm$0.7} \\
Video-MME & 49.9{\tiny$\pm$0.4} & 52.7{\tiny$\pm$0.3} & 51.9{\tiny$\pm$0.9} & 54.1{\tiny$\pm$0.6} & 56.3{\tiny$\pm$1.0} & 58.3{\tiny$\pm$0.2} & 58.0{\tiny$\pm$1.1} & 58.1{\tiny$\pm$1.2} \\
LongVideoBench & 48.9{\tiny$\pm$1.5} & 53.9{\tiny$\pm$0.5} & 55.7{\tiny$\pm$1.3} & 57.3{\tiny$\pm$1.7} & 60.5{\tiny$\pm$1.2} & 63.1{\tiny$\pm$0.8} & 64.0{\tiny$\pm$0.4} & 63.5{\tiny$\pm$1.1} \\
MLVU & 66.4{\tiny$\pm$0.4} & 68.8{\tiny$\pm$0.1} & 70.4{\tiny$\pm$0.5} & 72.6{\tiny$\pm$0.4} & 74.7{\tiny$\pm$0.6} & 75.1{\tiny$\pm$0.7} & 76.1{\tiny$\pm$0.7} & 76.5{\tiny$\pm$0.2} \\
\bottomrule
\end{tabular*}
\end{table*}

We also evaluate \ours on budgets outside the main evaluation, at 5 and 10 seconds, shorter than any training budget, and at 90 and 150 seconds, which are not among the four evaluation budgets of the main paper (\cref{fig:sweep,tab:supp_sweep_std}). \ours holds up well at the shorter budgets. At 10 seconds its accuracy with Sonnet captions is only 1.1 to 2.9 points below that at 15 seconds, and only 2.5 to 7.0\% of its answers are forced. Even at 5 seconds, a third of the shortest training budget, it answers most questions before the deadline, with 13 to 33\% forced answers depending on the benchmark and caption memory, and its mean accuracy over the four benchmarks with Sonnet captions is 55.7\% at 5 seconds and 59.0\% at 10 seconds. Both are above the 50.3\% of the best baseline at 15 seconds (\cref{tab:main}). Toward longer budgets, with Sonnet captions, the accuracy grows by 6.3 to 7.8 points from 10 to 60 seconds on every benchmark, but changes by only $-0.3$ to $+0.4$ points from 120 to 150 seconds, so most of the achievable accuracy comes within a minute.

\section{GRPO Training Curves}
\label{sec:supp_grpo_curves}

\begin{figure*}[t]
  \centering
  \includegraphics[width=\linewidth]{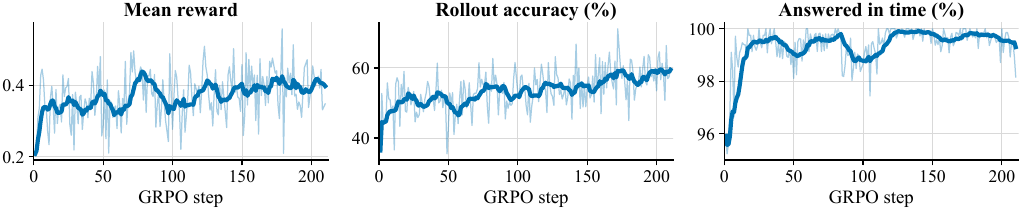}
  \caption{\textbf{GRPO training curves of \ours} (Qwen3-VL-8B captions, simulated A100-80GB clock), per step from step 1 to step 210. Thin lines show each step and thick lines the mean over the last 10 steps. The grounding judge is applied from step 51 on. Steps train on different questions, so part of the variation between steps comes from the questions.}
  \label{fig:supp_grpo_curves}
\end{figure*}

\Cref{fig:supp_grpo_curves} shows the training reward, the rollout accuracy and the share of rollouts answered in time of \ours during GRPO, from the first step to the final checkpoint at step 210. \ours follows GRPO without the grounding judge for its first 50 steps and adds the judge from step 51 on. Its rollout accuracy rises from 48\% over the first 10 steps to 59\% over the last 10, and it answers 99\% of its rollouts in time at the end of training.

% Tab. S11 must stay the 11th table (hard-coded in the main paper); it is described in Suppl. on prompts.
\begin{table*}[t]
  \centering
  \caption{\textbf{Budget strategy in the teacher prompt} (\cref{sec:sft}), contrasting a long and a short budget. Thought length follows the time left at each turn, and the other rows follow the budget. The strategy is removed from the SFT data.}
  \label{tab:supp_strategy}
  \small
  \begin{tabular}{p{0.13\textwidth} p{0.395\textwidth} p{0.395\textwidth}}
    \toprule
    & Ample time (\eg, $B = 120$\,s) & Short time (\eg, $B = 15$\,s) \\
    \midrule
    \midrule
    Thought length & 250 to 400 words with 90\,s or more left, deliberating in full and planning the next two or three retrievals & 10 to 30 words with 5 to 14\,s left (evidence, candidate, action), and a single line below 5\,s \\
    Retrievals & At least 12, each testing something new (a new window, wording or modality) & About 2 aimed caption searches, and a single one below 12\,s \\
    Frames & At least 4 frame retrievals on the narrow windows that captions point to, opened early & None unless only frames can settle the question, since frames make every later turn slower \\
    Verification & Tries to disprove the candidate with frames, a reworded query, or a search for the strongest alternative. Frames override captions for visual details & A quick check such as a reworded query, then commit \\
    When to answer & Not while more than half of the budget remains, and then in the finish window (6\,s or less left) & In the finish window (6\,s or less left), or once the time left is below about twice the cost of the last turn \\
    \bottomrule
  \end{tabular}
\end{table*}

\section{What the Time Reward and the Judge Teach}
\label{sec:supp_grpo_behavior}

\begin{table*}[t]
\centering
\caption{\textbf{What the time reward and the judge teach} (Claude Sonnet 5 captions), mean over the four benchmarks at 15 and 120 seconds, three seeds. Each question is first averaged over its seeds, then over the questions of a benchmark. The last column gives the paired difference between \ours and GRPO without the grounding judge at 120 seconds with a 95\% bootstrap interval over questions. Accuracy is recomputed from the same trajectories with MLVU as M-avg, and its interval is for the per-question accuracy (MLVU micro). A repeated call is a caption query or frame window issued twice in one episode.}
\label{tab:supp_grpo_behavior}
\scriptsize
\setlength{\tabcolsep}{4pt}
\begin{tabular*}{\textwidth}{@{\extracolsep{\fill}}l ccc c ccc c c@{}}
\toprule
 & \multicolumn{3}{c}{15\,s} && \multicolumn{3}{c}{120\,s} && 120\,s \\
\cmidrule{2-4} \cmidrule{6-8} \cmidrule{10-10}
Metric & \oursft & w/o judge & \ours && \oursft & w/o judge & \ours && \ours $-$ w/o judge \\
\midrule
\midrule
Accuracy (\%) & 58.5 & 58.5 & 60.7 && 64.0 & 64.3 & 67.7 && $+3.3$ [2.3, 4.2] \\
Forced answers (\%) & 8.7 & 1.1 & 2.0 && 22.3 & 5.0 & 0.02 && $-5.0$ [$-5.5$, $-4.6$] \\
Gap from last new evidence to answer (s) & 1.4 & 2.5 & 2.0 && 10.6 & 19.2 & 8.8 && $-10.4$ [$-10.8$, $-10.1$] \\
Questions with a repeated call (\%) & 13.5 & 0.3 & 0.3 && 23.5 & 6.8 & 2.2 && $-4.6$ [$-5.2$, $-4.0$] \\
\bottomrule
\end{tabular*}
\end{table*}

\Cref{tab:supp_grpo_behavior} compares the behavior of \oursft, GRPO without the grounding judge and \ours with Claude Sonnet 5 captions. The analysis reads the evaluation episodes of these models, and differences are paired over questions with 95\% bootstrap intervals. The Qwen3-VL-8B caption memory shows the same pattern for every metric below.

The two parts of the GRPO stage teach different things. The reward of \cref{eq:reward} without the judge teaches the agent to answer before the deadline, and the grounding judge teaches it to base its answer on the evidence it retrieves, which is where the accuracy gain comes from.

\paragraph{The time reward teaches the agent to answer before the deadline.} With GRPO without the judge, whose reward adds the deadline and format terms to correctness, forced answers at 120 seconds drop from 22.3\% to 5.0\% of the questions and questions with a repeated call from 23.5\% to 6.8\%. In the last tenth of the budget, a turn of \oursft is an answer with probability 0.08 to 0.26, against 0.83 to 0.96 for GRPO without the judge at 30 to 120 seconds. This policy fills the budget instead of finishing early, however. It answers after 106.3 seconds of a 120-second budget on average (\cref{tab:supp_longer_budget}), waits 19.2 seconds between its last new evidence and its answer, against 10.6 seconds for \oursft, and returns to spans it has already seen more often (revisit rate 0.41 against 0.28).

\paragraph{The judge teaches the agent to ground its answer.} Adding the judge raises the per-question accuracy by 2.0 to 3.3 points at every budget, with every interval above zero, while GRPO without the judge keeps the accuracy of \oursft ($+0.1$ to $+0.8$ points, every interval includes zero). At 120 seconds, \ours answers after 48.8 seconds on average instead of 106.3.

\paragraph{No sign of shortcuts.} Answers given within the first 10\% of the budget stay at or below 0.03\% of the questions for every model. At 60 and 120 seconds, at most 2.4\% of the in-time answers of the three models come without a frame call (at most 1.0\% for \ours), and the answers of \ours given within the first quarter of a 60- or 120-second budget are 78 to 93\% correct, which points to easy questions rather than guessing. GRPO also makes the policy more consistent across seeds. Two seeds disagree on the correctness of an answer for 20.9\% of the question and budget pairs with \oursft, 16.8\% without the judge and 13.3\% with \ours.

\section{Using a Longer Budget}
\label{sec:supp_longer}

\begin{table*}[t]
\centering
\caption{\textbf{Using a longer budget}, 60\,s $\rightarrow$ 120\,s (Claude Sonnet 5 captions), mean over the four benchmarks and three seeds, aggregated as in \cref{tab:supp_grpo_behavior}. Accuracy uses MLVU M-avg. Answer time includes forced answers. The gap runs from the end of the last retrieval that returned something not seen before to the answer. The 120-second values of the three trained models are those of \cref{tab:supp_grpo_behavior}.}
\label{tab:supp_longer_budget}
\scriptsize
\setlength{\tabcolsep}{3pt}
\begin{tabular*}{\textwidth}{@{\extracolsep{\fill}}l cccccc@{}}
\toprule
Model & Accuracy (\%) & Answer time (s) & Forced (\%) & Repeated call (\%) & Gap from new evidence (s) & Frames viewed \\
\midrule
\midrule
Zero-shot & 53.3 $\rightarrow$ 53.5 & 7.0 $\rightarrow$ 8.6 & 0.8 $\rightarrow$ 0.7 & 1.4 $\rightarrow$ 2.5 & 3.7 $\rightarrow$ 4.5 & 8.0 $\rightarrow$ 10.4 \\
\oursft & 63.7 $\rightarrow$ 64.0 & 37.8 $\rightarrow$ 100.1 & 10.2 $\rightarrow$ 22.3 & 12.1 $\rightarrow$ 23.5 & 4.5 $\rightarrow$ 10.6 & 51.7 $\rightarrow$ 80.8 \\
GRPO w/o judge & 63.6 $\rightarrow$ 64.3 & 48.4 $\rightarrow$ 106.3 & 3.6 $\rightarrow$ 5.0 & 1.9 $\rightarrow$ 6.8 & 8.8 $\rightarrow$ 19.2 & 51.2 $\rightarrow$ 87.1 \\
\ours & 66.1 $\rightarrow$ 67.7 & 25.4 $\rightarrow$ 48.8 & 0.19 $\rightarrow$ 0.02 & 1.3 $\rightarrow$ 2.2 & 5.3 $\rightarrow$ 8.8 & 73.7 $\rightarrow$ 106.4 \\
\bottomrule
\end{tabular*}
\end{table*}

\Cref{tab:supp_longer_budget} shows how each model uses the extra time when the budget grows from 60 to 120 seconds. Zero-shot answers after a few turns at both budgets, so its accuracy and answer time barely change. \oursft more than doubles its answer time to 100 seconds and is forced on 22\% of the questions at 120 seconds, and its accuracy rises by only 0.3 points. GRPO without the judge rarely gets forced, but it also fills the budget, with an answer time of 106 seconds and a gap of 19 seconds after its last new evidence. \ours also takes more time, but it answers after 48.8 seconds, less than half of the budget, is almost never forced, views 33 more frames and gains 1.6 points.

\paragraph{\ours spends the extra time mainly on reasoning.} Beyond the averages of \cref{tab:supp_longer_budget}, we compare the episodes of \ours for the same question and seed at 60 and 120 seconds (Claude Sonnet 5 captions, pooled over the four benchmarks and three seeds), and measure how its opening, its reasoning length and its coverage of the video change. The opening is the same. The first three actions are identical in 74.9\% of the pairs, close to the 76.8 to 79.4\% of two seeds at the same budget, and the first 30 seconds contain the same number of frame calls (2.6 against 2.7). What grows is the reasoning. The first thought grows from 113 to 511 tokens on average (1.3 to 5.8 seconds), and the share of the used time spent in model calls (prefill and text generation) from 81\% to 87\%. The agent also looks more closely at the parts of the video it has chosen. It covers 28.6\% instead of 24.3\% of the video with 30-second captions and frames and returns to spans it has seen more often (revisit rate 0.363 instead of 0.314), but touches about as many 10-minute windows (2.7 instead of 2.6). It does not name answer options in its queries more often (14\% of the queries at both budgets).

\section{Are Correct Answers Grounded?}
\label{sec:supp_luck}

\begin{table}[t]
\centering
\caption{\textbf{Accuracy and grounded accuracy on LVBench} (\%), three seeds $\times$ 1,549 questions per cell, judged by Claude Opus 5.5 and GPT-6.1 Sol with the grounding judge used in training. Grounded accuracy is the share of all questions answered correctly and judged grounded. Columns 60 and 120 are budgets in seconds. Best per column and caption memory in bold.}
\label{tab:supp_luck}
\scriptsize
\setlength{\tabcolsep}{3pt}
\begin{tabular*}{\linewidth}{@{\extracolsep{\fill}}l cc cccc@{}}
\toprule
 & \multicolumn{2}{c}{Acc.} & \multicolumn{4}{c}{Grounded accuracy} \\
\cmidrule(lr){2-3} \cmidrule(lr){4-7}
 & & & \multicolumn{2}{c}{Opus 5.5} & \multicolumn{2}{c}{GPT-6.1 Sol} \\
Model & 60 & 120 & 60 & 120 & 60 & 120 \\
\midrule
\midrule
\multicolumn{7}{>{\columncolor{grprow}}l}{\textit{Claude Sonnet 5 captions}} \\
\oursft & 63.5 & 62.4 & 57.0 & 55.3 & 56.8 & 55.2 \\
GRPO w/o judge & 61.0 & 62.8 & 54.3 & 56.2 & 56.1 & 57.5 \\
\ours & \textbf{64.6} & \textbf{65.9} & \textbf{59.7} & \textbf{61.3} & \textbf{60.5} & \textbf{62.3} \\
\midrule
\multicolumn{7}{>{\columncolor{grprow}}l}{\textit{Qwen3-VL-8B captions}} \\
\oursft & 59.0 & 60.2 & 51.9 & 52.6 & 51.6 & 51.7 \\
GRPO w/o judge & 59.8 & 61.1 & 52.0 & 53.8 & 53.5 & 55.5 \\
\ours & \textbf{62.1} & \textbf{63.8} & \textbf{57.2} & \textbf{58.3} & \textbf{57.9} & \textbf{59.2} \\
\bottomrule
\end{tabular*}
\end{table}

A correct answer can be a lucky guess. To count only correct answers that are grounded in the retrieved evidence, we apply the grounding judge that filters the SFT data and gates the reward in GRPO, with the same prompt and the same GOOD or BAD verdict, to every correct LVBench answer of \oursft, GRPO without the judge and \ours at 60 and 120 seconds, for both caption memories and all three seeds, 34,672 correct answers in total. As in training, the judge sees the full trajectory, every frame the agent viewed and the chosen option, which it is told is correct. Two judges give one vote each. Claude Opus 5.5 is the judge used in training, and GPT-6.1 Sol, from a different model family, checks its verdicts. GPT-6.1 Sol accepts at most 100 images per request, so for 19\% of the episodes the earliest frame calls are left out until the request fits. For Opus, which takes up to 200 images, this happens in 353 episodes. A content filter of the API blocked the Opus request for 426 answers, which have no Opus verdict. The two judges agree on 95.2\% of the answers that both scored (Cohen's $\kappa = 0.73$). In \cref{tab:supp_luck}, grounded accuracy is the share of all questions answered correctly and judged GOOD, where correct answers without a verdict count at the GOOD rate of their cell.

\ours has the highest grounded accuracy of the three models in all eight settings of judge, caption memory and budget, and the grounding judge in GRPO accounts for this. From GRPO without the judge to \ours at the same budget, accuracy rises by 2.3 to 3.6 points, and grounded accuracy rises more, by 4.5 to 5.4 points under Opus and by 3.7 to 4.8 points under GPT-6.1 Sol. From 60 to 120 seconds, the grounded accuracy of \ours rises by 1.1 to 1.8 points under both judges and both caption memories, close to its rise in accuracy (1.3 and 1.7 points), so the extra correct answers at 120 seconds are mostly judged grounded.

\section{Case Studies}
\label{sec:supp_cases}

\begin{figure*}[t]
  \centering
  \includegraphics[width=0.95\linewidth]{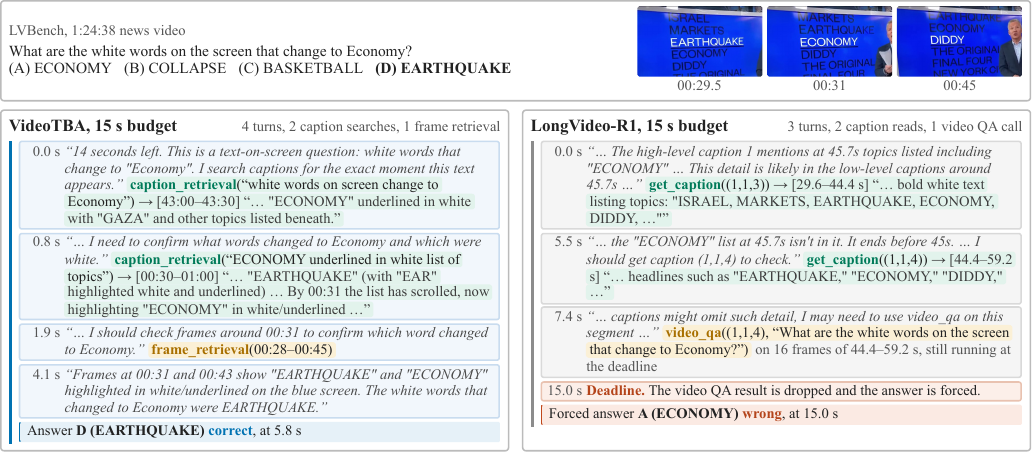}
  \caption{\textbf{\ours and LongVideo-R1 on an LVBench question about on-screen text (ID 5275) with a 15-second budget} (seed 701, Claude Sonnet 5 captions). \ours answers correctly after two caption searches and one frame retrieval, at 5.8 seconds. LongVideo-R1 is still waiting for its video QA call at the deadline, and its forced answer is wrong. Green marks text tools and orange marks frame tools. Times are elapsed seconds at the start of each turn, and thoughts are copied from the logs and shortened with ellipses.}
  \label{fig:supp_case5275}
\end{figure*}

\begin{figure*}[t]
  \centering
  \includegraphics[width=0.95\linewidth]{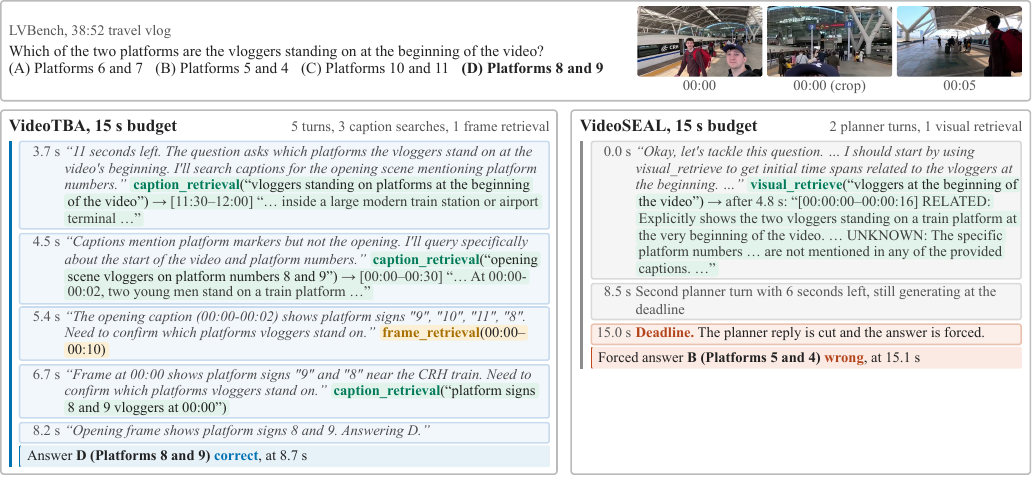}
  \caption{\textbf{\ours and VideoSEAL on an LVBench question about platform signs (ID 3078) with a 15-second budget} (seed 701, Claude Sonnet 5 captions). \ours answers correctly after three caption searches and one frame retrieval of the first ten seconds. VideoSEAL is cut during its second planner turn, and its forced answer is wrong. Green marks text tools and orange marks frame tools. Times are elapsed seconds at the start of each turn, and thoughts are copied from the logs and shortened with ellipses.}
  \label{fig:supp_case3078}
\end{figure*}

\begin{figure*}[t]
  \centering
  \includegraphics[width=0.95\linewidth]{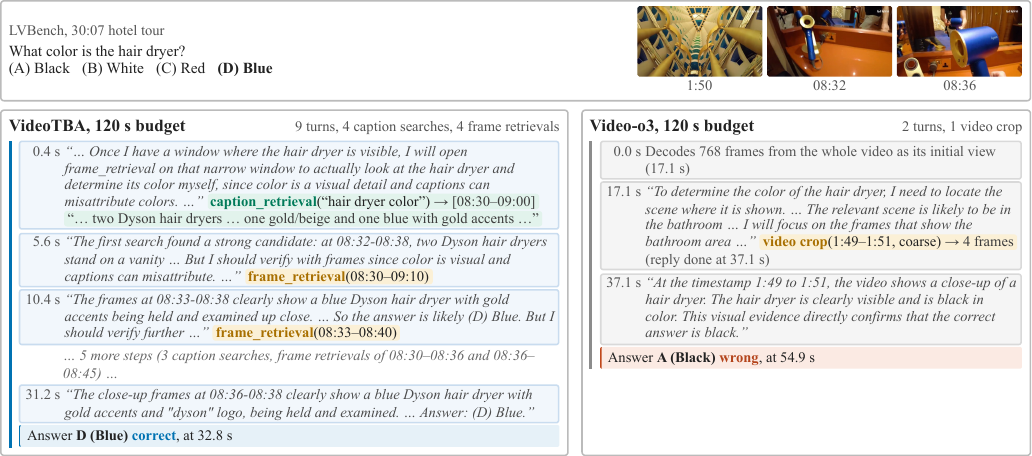}
  \caption{\textbf{\ours and Video-o3 on an LVBench question about a hair dryer (ID 3023) with a 120-second budget} (seed 701, Claude Sonnet 5 captions). Both answer before the deadline. \ours answers Blue after four frame retrievals of the scene with the hair dryers. Video-o3 crops 1:49 to 1:51, which shows no hair dryer, and answers Black. Green marks text tools and orange marks frame tools. Times are elapsed seconds at the start of each turn, and thoughts are copied from the logs and shortened with ellipses.}
  \label{fig:supp_case3023}
\end{figure*}

\begin{figure*}[t]
  \centering
  \includegraphics[width=0.95\linewidth]{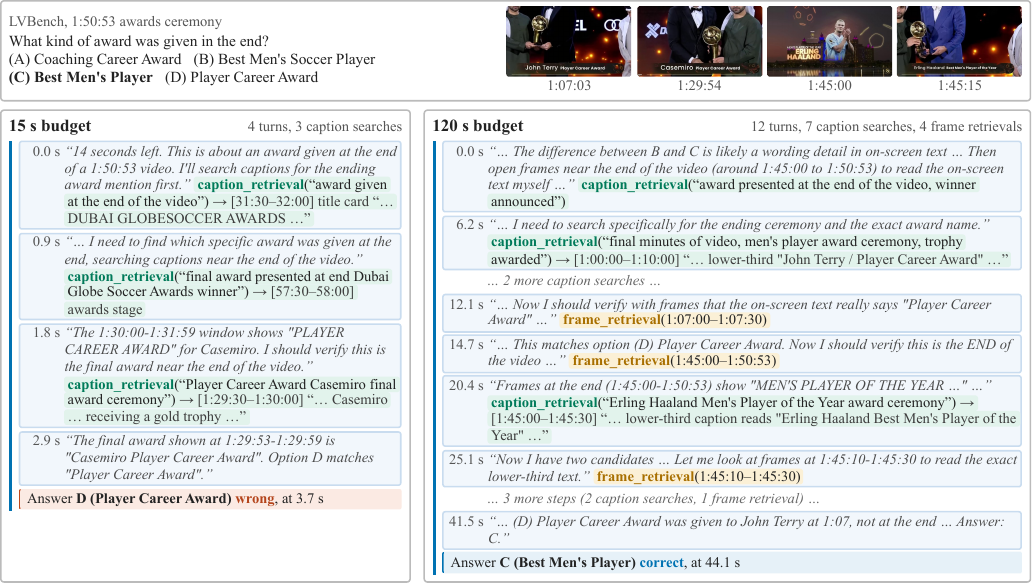}
  \caption{\textbf{\ours on an LVBench question about the final award (ID 1841) with budgets of 15 seconds (left) and 120 seconds (right)} (seed 701, Claude Sonnet 5 captions). At 15 seconds it answers Player Career Award after three caption searches. At 120 seconds it answers Best Men's Player after seven caption searches and four frame retrievals, three of them in the last six minutes of the video. Green marks text tools and orange marks frame tools. Times are elapsed seconds at the start of each turn, and thoughts are copied from the logs and shortened with ellipses.}
  \label{fig:supp_case1841traj}
\end{figure*}

\begin{figure*}[t]
  \centering
  \includegraphics[width=0.95\linewidth]{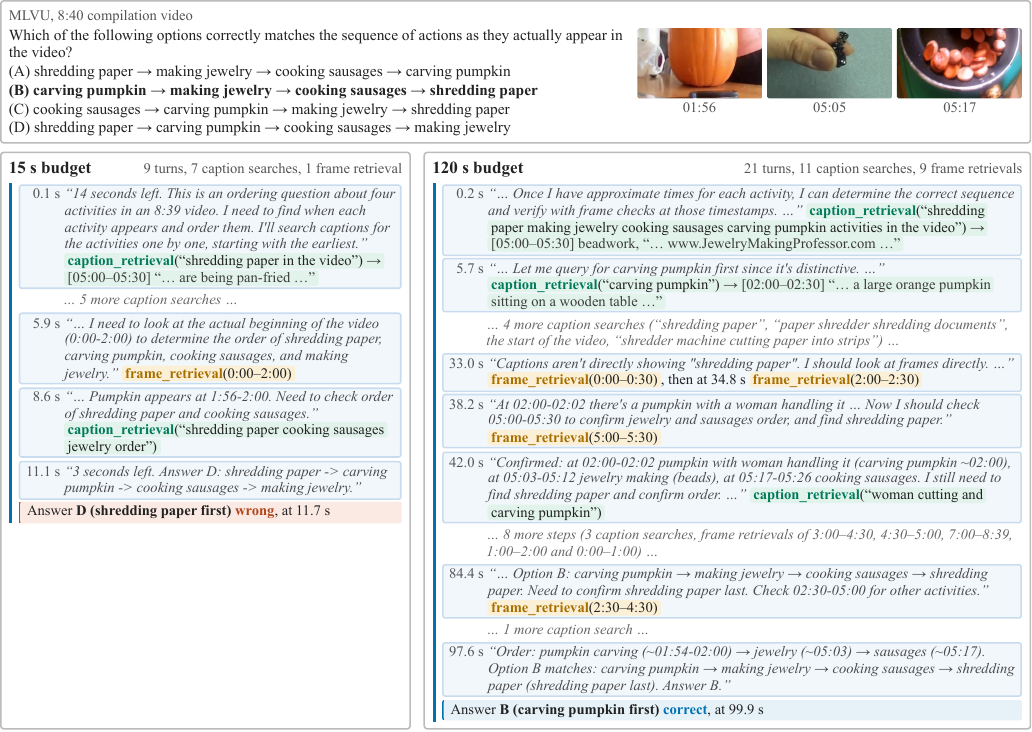}
  \caption{\textbf{\ours on an MLVU ordering question (ID order\_0216) with budgets of 15 seconds (left) and 120 seconds (right)} (seed 701, Claude Sonnet 5 captions). At 15 seconds it answers wrongly after seven caption searches and one frame retrieval. At 120 seconds it opens nine frame windows across the video and answers correctly after 99.9 seconds. Green marks text tools and orange marks frame tools. Times are elapsed seconds at the start of each turn, and thoughts are copied from the logs and shortened with ellipses.}
  \label{fig:supp_case0216}
\end{figure*}

We show three questions on which \ours and a baseline run with the same budget and seed, and three questions answered by \ours at different budgets, all with Claude Sonnet 5 captions. They were selected to illustrate patterns and are not a random sample. Times are seconds since the question was asked.

\paragraph{Reading on-screen text in a news video before the deadline (LVBench).} \Cref{fig:supp_case5275} compares \ours with LongVideo-R1 at 15 seconds. \ours makes two caption searches and one frame retrieval of 00:28 to 00:45 and answers correctly after 5.8 seconds. LongVideo-R1 spends 5.5 seconds on its first reply, reads two caption segments and is still waiting for a video QA call on 44.4 to 59.2 seconds when the deadline forces a wrong answer. In all three seeds \ours answers correctly before the deadline and LongVideo-R1 gives a wrong forced answer.

\paragraph{Reading a platform sign in a travel vlog before the deadline (LVBench).} In \cref{fig:supp_case3078}, the question asks for the platform numbers at the start of a travel vlog, and the signs 9 and 8 are visible above the platform at 00:00. \ours makes three caption searches and one frame retrieval of 00:00 to 00:10 and answers Platforms 8 and 9 after 8.7 seconds. VideoSEAL spends 3.8 seconds on its first planner reply and 4.8 seconds on a visual retrieval, whose summary marks the platform numbers as unknown, and it is cut during its second planner turn. In all three seeds \ours is correct and VideoSEAL gives a wrong forced answer.

\paragraph{Answering in time with weak evidence in a hotel tour (LVBench).} With 120 seconds both methods answer before the deadline (\cref{fig:supp_case3023}). \ours finds two Dyson hair dryers with its first caption search, opens four frame windows between 08:30 and 09:10 that show the blue dryer, and answers Blue after 32.8 seconds. Video-o3 decodes 768 frames for 17.1 seconds and crops 1:49 to 1:51, where the frames show the hotel atrium and no hair dryer. Its reply states that this crop shows a black hair dryer, and it answers Black after 54.9 seconds. In all three seeds \ours is correct and Video-o3 answers wrongly before the deadline.

\paragraph{A longer search finds the right award in an awards ceremony (LVBench).} The video is a 1:50:53 recording of the Dubai Globe Soccer Awards, and the question asks which award was given at the end, with the options Coaching Career Award, Best Men's Soccer Player, Best Men's Player (correct) and Player Career Award. At 15 and 60 seconds, \ours answers wrongly in all three seeds, five times out of six with Player Career Award. Within three caption searches it finds a Player Career Award segment that matches the option word for word. At 60 seconds it checks the frames of that segment and of the last 53 seconds of the video, but the final award lies between the two windows it opens, and it answers after 18.8 seconds with 41 seconds unused. At 120 seconds it answers correctly in all three seeds (\cref{fig:supp_case1841traj}). Its first turn takes 6.2 seconds, almost all of it for writing 533 tokens, against 60 to 92 tokens at shorter budgets. This thought states ``The difference between B and C is likely a wording detail in on-screen text'' and that it will ``open frames near the end of the video (around 1:45:00 to 1:50:53) to read the on-screen text myself''. In seed 701, after a frame retrieval of 1:45:00 to 1:50:53, a caption search returns the lower third ``Erling Haaland Best Men's Player of the Year'', and after four more retrievals it answers Best Men's Player at 44.1 seconds.

\paragraph{More frame checks for an ordering question in a compilation video (MLVU).} The question asks for the order of four activities in an 8:40 compilation video (correct answer B, carving pumpkin first). At 15 seconds \ours makes seven caption searches and one frame retrieval of the first two minutes and answers D after 11.7 seconds (\cref{fig:supp_case0216}). At 120 seconds it makes eleven caption searches and nine frame retrievals, states the times of carving pumpkin, making jewelry and cooking sausages, and answers B after 99.9 seconds. It is wrong at 15 seconds and correct at 120 seconds in all three seeds.

\paragraph{Longer checking ends in a wrong count in a cartoon (LVBench, a failure).} The question asks how many people carry a sedan chair in a 1:01:06 cartoon (correct answer six). At every budget, the first caption search returns two captions, one mentioning four bearers and one six, and the first frame retrieval covers the same 20 seconds. Up to 60 seconds the agent answers after about 10 seconds, correctly in 8 of 9 runs. At 120 seconds in seed 701, its second thought states ``So captions conflict: 4 vs 6. I must count from frames myself.'' It then makes five frame retrievals and one caption search between 4.9 and 40.8 seconds, and its final thought states ``The `six bearers' captions seem to be miscounts.'' At 120 seconds it answers four in 2 of 3 seeds.

\section{Prompts}
\label{sec:supp_prompts}

\Cref{tab:supp_strategy} summarizes the budget strategy given to the teacher. Below we list the key sections of the prompts of our agent. The full system prompt also contains a reply-format section, which requires one Thought and one Action per turn, and rules on grounding answers in tool results.

\newpage
\paragraph{Tools (abridged from the system prompt).}
\begin{scriptsize}
\begin{verbatim} 
You have three tools. Each call decides only WHERE to look;
how much comes back is fixed.
 
caption_retrieval(query)
  Searches the captions by semantic similarity to `query`
  and returns the 3 best. Results are labelled with their
  window, e.g. "12:00 - 12:30 (30sec window)" or
  "10:00 - 20:00 (10min window)".
 
frame_retrieval(start, end)
  Returns 32 frames sampled uniformly between `start` and
  `end`. A wide interval buys coverage at the cost of
  spacing the frames far apart; a narrow one does the
  opposite.
 
answer(choice)
  Finish. `choice` is one of the option letters.
 \end{verbatim}
\end{scriptsize}
For intervals shorter than 32 seconds, frame retrieval returns every indexed frame, sampled at 1 fps.

\paragraph{Time budget (appended to the system prompt).}
The agent is told that every message ends with its remaining time, but not how long each tool takes.
\begin{scriptsize}
\begin{verbatim} 
You are under a hard time limit.
 
Each message you receive ends with a line reading
"Time remaining: N seconds." That is the wall-clock time
left to finish this question. Every turn you take and
every tool you call spends some of it.
 
You must emit Action: answer(choice=...) while time still
remains. If the limit runs out first, your chance to
answer is gone and a guess is recorded for you, which is
almost always wrong. Answering early on decent evidence
beats running out of time while looking for perfect
evidence.
 
So budget your search: decide what the single most
valuable retrieval is, do that, and re-check the remaining
time before deciding whether you can afford another. As
the time gets short, stop retrieving and answer with the
best option your evidence supports.
 \end{verbatim}
\end{scriptsize}

\paragraph{Teacher time budget (abridged, $B = 60$\,s).}
The teacher prompt replaces the paragraph above with a longer budget block, which states the budget, the latencies of the student on our A100 clock, a plan that scales with $B$, and the Thought lengths of \cref{tab:supp_strategy}. Its opening reads as follows. The numbers in the plan change with $B$, and the block is removed from the SFT data.
\begin{scriptsize}
\begin{verbatim} 
You are under a hard wall-clock limit. Your budget for
this question is 60 seconds. Every message you receive
ends with "Time remaining: N seconds." -- the time left
at that moment. If it reaches zero before you have
called answer(), your chance is gone and a guess is
recorded for you, which is almost always wrong.
 
The budget exists to be used. Only correctness counts:
a correct answer given near the end of the budget is
worth everything, finishing early earns nothing, and
unspent seconds are simply thrown away.
 
WHAT TIME COSTS ON THIS SYSTEM (measured -- plan with
these numbers)
  caption_retrieval   about 0.1 seconds
  frame_retrieval     about 1 second for 32 frames from a
                      narrow interval, up to about 3.3
                      seconds for a wide one
  one turn of yours   about 0.3 seconds, plus about 1
                      second for every 60 words you write
  frames in context   the turn that first reads 32 new
                      frames costs about 1.6 seconds more
  long conversations  every turn gets somewhat slower as
                      the conversation grows
 
YOUR PLAN FOR THIS 60-SECOND BUDGET
  more than 33 seconds left  search for the evidence
                             that decides the question
  33 down to 6 seconds left  test your candidate against
                             the strongest alternative
  6 seconds or fewer left    answer in that turn
  frame calls  at least 2 frame_retrieval calls
  tests        at least 2 steps (a frame check counts
               as one)
  never        answer while more than half of the
               budget (30 seconds) remains
 \end{verbatim}
\end{scriptsize}

\paragraph{Remaining time.}
The first user message carries the question, and every later message is a tool result. Both end with the current remaining time, rounded down to whole seconds, for example \texttt{Time remaining: 26 seconds.}

\paragraph{Forced answer.}
When the time runs out, the harness appends the following instruction (shown for a question with four options), prefills the assistant turn with \texttt{Action: answer(choice="}, and restricts the next token to the option letters. The letter is sampled with the same decoding settings as the rest of the episode.
\begin{scriptsize}
\begin{verbatim} 
Time is up. You must answer now with the evidence you
already have. Reply with exactly one character: A, B, C,
or D. Nothing else.
 \end{verbatim}
\end{scriptsize}

\paragraph{Baselines.}
All six baselines keep their own prompts and receive the same three budget elements. The budget is stated together with the sentence ``When the time runs out you must answer immediately.'', in the first user message for LongVideo-R1 and at the end of the system prompt for VideoSEAL. Every step appends ``Time remaining: $\lfloor r_k \rfloor$ seconds.'' At the deadline, each method receives a forced-answer request restricted to the option letters. MERIT, VTS, Video-o3 and WorldMM receive the budget statement, the remaining time and the forced answer in the same way, adapted to the prompts of each method. For LongVideo-R1 we send its own last-round message, ``This is the last round. You must provide the final answer in this round.'', and prefill a short reasoning step stating that the time has run out, followed by the answer tag. For VideoSEAL, the planner is asked once more with all evidence gathered before the deadline and a short notice that the time is up, with thinking disabled and temperature 0. If an earlier inspection already returned an answer, that answer is used instead.

\section{Limitations}
\label{sec:supp_limits}

\ours builds its caption memory offline, before any question is asked, so the time budget covers answering. Extending the budget to settings where the memory grows while the video streams in is a natural next step. We measure latency for one request at a time. Batching and scheduling across concurrent requests are handled by the serving system and can be combined with \ours, since the agent acts on the remaining time it is given. Finally, the grounding reward in GRPO comes from a frame-aware judge served through an API. A cheaper grounding signal, such as a smaller local judge, could further reduce the cost of training.

\end{document}